\pdfoutput=1
\documentclass[11pt,a4paper]{article}

\usepackage[T1]{fontenc}
\usepackage[utf8]{inputenc}
\usepackage{lmodern}
\usepackage{microtype}
\usepackage[margin=1in]{geometry}
\usepackage{authblk}
\usepackage{amsmath}
\usepackage{amssymb}
\usepackage{amsthm}
\usepackage{listings}
\usepackage{forest}
\usepackage{linguex}
\usepackage{placeins}
\usepackage{cite}
\usepackage[hidelinks,
  pdftitle={Path Grammars: Separating Surface Order from Structure in Incremental Syntax},
  pdfauthor={Aarne Talman and Stergios Chatzikyriakidis}]{hyperref}

\AtBeginDocument{}

\numberwithin{equation}{section}

\theoremstyle{plain}
\newtheorem{theorem}{Theorem}
\newtheorem{proposition}[theorem]{Proposition}

\newtheorem{corollary}[theorem]{Corollary}

\theoremstyle{definition}
\newtheorem{definition}{Definition}
\newtheorem{example}{Example}

\theoremstyle{remark}
\newtheorem{remark}{Remark}

\newcommand{\w}[1]{\textit{#1}}                  
\newcommand{\stk}[1]{\langle #1 \rangle}         
\newcommand{\der}[1]{\Rightarrow_{#1}}           
\newcommand{\ders}[1]{\Rightarrow^{*}_{#1}}      
\newcommand{\Trm}{\mathrm{Trm}}
\newcommand{\yield}{\mathrm{yield}}
\newcommand{\LINK}[2]{\mathrm{LINK}_{#1}(#2)}
\newcommand{\Lk}[1]{\mathsf{L}(#1)}
\newcommand{\slc}[3]{#1/#2[#3]}                  
\newcommand{\pr}[2]{(#1,\,#2)}                   
\newcommand{\rw}[1]{\textup{RW#1}}
\newcommand{\Gflat}{G^{\flat}}
\newcommand{\sst}[2]{#1/#2}                     
\newcommand{\fl}[2]{#1[#2]}                     
\newcommand{\route}[1]{\xrightarrow{\,\mathrm{#1}\,}}  
\newcommand{\Gnat}{G^{\natural}}
\newcommand{\dd}{\mathinner{\ldotp\ldotp}}       

\title{Path Grammars: Separating Surface Order from Structure in Incremental Syntax}

\author[1]{Aarne Talman}
\author[2]{Stergios Chatzikyriakidis}

\affil[1]{University of Helsinki, Helsinki, Finland\protect\\ \texttt{aarne.talman@helsinki.fi}}
\affil[2]{Institute for Language and Speech Processing, Athena Research Center, Athens, Greece\protect\\ \texttt{s.chatzikyriakidis@athenarc.gr}}

\date{}

\begin{document}

\maketitle

\begin{abstract}
Human sentence processing is incremental, but phrase-structure grammars are usually given a semantics in which the order of rule applications plays no role. In this paper we introduce \emph{Path Grammars}, a family of rewriting systems in which derivations follow a stack-controlled path traversing a phrase-structure tree from left to right. At each branching node, one child expands immediately while its right sister waits on a control stack, emitting words in surface order and maintaining a connected partial tree throughout. We prove that basic Path Grammars derive exactly the unlabelled derivation trees of context-free grammars. Extending the item structure with slashed categories (carrying filler terms) and LINK structures inspired by Dynamic Syntax enriches the assigned syntactic structures while preserving context-freeness and cubic-time recognition. Letting a slashed category carry a stack of pending fillers makes the formalism mildly context-sensitive: its languages are linear indexed languages, recognisable in polynomial time, and it generates cross-serial dependencies, as in Swiss German, with every argument placed in its canonical position. The crossing arises from the interaction between the filler stack and the control stack. The correspondence theorems, the incrementality results, the linear indexed upper bound and the cross-serial example are mechanised in the Rocq proof assistant.
\end{abstract}

\noindent\textbf{Keywords:} Path Grammars, context-free grammars, incremental syntax, slash categories, cross-serial dependencies, Dynamic Syntax, linear indexed grammars, generative capacity, Rocq.

\section{Introduction}\label{sec:intro}

Human sentence processing is incremental: listeners integrate each word into a connected interpretation as soon as it is heard rather than waiting for the end of a constituent \cite{abney1991memory,resnik1992left,sturt2005processing}. Grammar formalisms that take this seriously, most prominently Dynamic Syntax \cite{kempson2001dynamic,cann2005dynamics}, model syntax as the left-to-right growth of a tree. Standard phrase-structure grammars, in contrast, are usually given a declarative rewrite semantics in which the order of rule applications plays no role.

This paper proposes \emph{Path Grammars},\footnote{The original formulation of Path Grammars was developed in collaboration with Wilfried Meyer-Viol (personal communication, 2006).} a compact formalism that sits between the two traditions. A Path Grammar has the rules of a context-free grammar (CFG) in Chomsky normal form. Each binary rule, however, is written $A \rightarrow [B]C$. When $A$ is rewritten, the left daughter $C$ is expanded immediately and its right sister $B$ is deferred on a control stack. A derivation therefore follows a \emph{path} from the root of a (sub)tree to its leftmost word, and deferred sisters are expanded, by the same mechanism, when they are popped. Words are emitted in surface order, and the derivation constructs a bracketed term recording the tree as it goes.

In basic context-free derivations, surface word order and the yield of the derivation tree coincide. Natural language syntax, however, routinely pulls apart where a constituent is heard and where it is interpreted. In topicalisation (\w{Bill, Mary likes}), the object is heard first but interpreted after the verb, and in relative clauses (\w{the man who Mary saw laughed}), the head noun phrase is shared between two clauses. Phrase-structure grammars typically relate the two positions indirectly, through movement, empty traces or co-indexation, and often rely on a separate step that reconstructs the filler in its canonical position. Path Grammars instead separate the order in which words are emitted from the structure that is built. The emitted sequence follows the surface order incrementally, while the constructed term places fronted fillers \emph{in situ} and copies hosts into linked adjuncts, so that no separate reconstruction step is needed.

The paper does not aim to introduce a new class of string languages, nor does it propose a new tabular parsing algorithm. Rather, following Dynamic Syntax and the deductive view of parsing \cite{shieber1995principles}, it models parsing at the level of the grammar's operational semantics: words are emitted in surface order, and every intermediate item describes a connected partial tree. We give machine-checked proofs that this semantics is equivalent to context-free grammars at the level of unlabelled derivation trees and that, with stacks of fillers, it stays within the linear indexed languages while generating cross-serial dependencies. Making the focus and deferred stack explicit in the grammar's own operational semantics allows non-local displacement and tree-linking to be stated directly as local rewrite rules.

The main contributions of this paper are as follows:
\begin{enumerate}
  \item We present the operational semantics for Path Grammars (Section~\ref{sec:pg}) and prove that a Path Grammar derives exactly the unlabelled derivation trees of its underlying CFG while emitting words in surface order (Theorem~\ref{thm:equivalence}, Corollaries~\ref{cor:weak} and~\ref{cor:incremental}).
  \item We extend the formalism with \emph{slashed categories}, adapted from GPSG \cite{gazdar1985gpsg}, and \emph{LINK structures}, adapted from Dynamic Syntax (Section~\ref{sec:epg}). Slashed categories retain the generated term for a fronted constituent until it is placed in its canonical position, and LINK structures generate adjuncts as separate trees containing copies of the host.
  \item We prove that these extensions do not increase weak generative capacity: all extended Path Grammars generate context-free languages recognisable in cubic time (Theorem~\ref{thm:epg-cf}, Corollary~\ref{cor:epg-cf}). What changes is the \emph{structure} assigned to the sentence, and we characterise exactly the terms that the extensions build (Theorem~\ref{thm:epg-trees}). The incrementality result extends to them, with fronted fillers held by the slashed categories that will place them (Corollary~\ref{cor:epg-incremental}).
  \item We let a slashed category carry a \emph{stack} of pending fillers (Section~\ref{sec:ssg}). We prove that the resulting stacked-slash grammars generate linear indexed languages (Theorem~\ref{thm:ss-lig}) and, together with the cross-serial grammar below, form a mildly context-sensitive class (Corollary~\ref{cor:ss-mcs}), and that extended Path Grammars embed with at most one pending filler per category (Proposition~\ref{prop:ss-embed}). We characterise the terms they build and extend the incrementality result to them (Theorem~\ref{thm:ss-trees}, Corollary~\ref{cor:ss-incremental}). A grammar for the Swiss German verb cluster generates the cross-serial dependencies of Shieber~\cite{shieber1985evidence}, with each noun phrase placed as the argument of its verb (Proposition~\ref{prop:vc}).
  \item We mechanise these results in Rocq, with no additional axioms (Appendix~\ref{app:coq}).
\end{enumerate}
Section~\ref{sec:prelim} sets out notation and preliminaries, Section~\ref{sec:examples} illustrates the context-free formalisms through derivations of English sentences, Section~\ref{sec:related} situates the formalism in the literature, and Section~\ref{sec:discussion} discusses efficiency, coverage, and open questions.

\section{Context-free grammars and bracketed terms}\label{sec:prelim}

\begin{definition}[Context-free grammar]\label{def:cfg}
A \emph{context-free grammar} is a tuple $G = (N, T, S, R)$ where $N$ and $T$ are disjoint finite sets of non-terminal and terminal symbols, $S \in N$ is the start symbol, and $R$ is a finite set of productions $A \rightarrow \beta$ with $A \in N$ and $\beta \in (N \cup T)^*$.
\end{definition}

The one-step rewrite relation is $\alpha A \gamma \Rightarrow \alpha\beta\gamma$, when $(A \rightarrow \beta) \in R$ and $\alpha,\gamma \in (N \cup T)^*$; $\Rightarrow^*$ is its reflexive transitive closure. The \emph{string language} of $G$ is $\mathcal{L}(G) = \{ w \in T^* \mid S \Rightarrow^* w\}$, and its \emph{tree language} is the set of derivation trees with root $S$ and a terminal yield. Two grammars are \emph{weakly equivalent} if they have the same string language and \emph{strongly equivalent} if they also have the same tree language. Two grammars are \emph{structurally equivalent} if they have the same unlabelled tree languages.

$G$ is in \emph{Chomsky Normal Form} (CNF) when every production has the form $A \rightarrow BC$ ($B, C \in N$) or $A \rightarrow a$ ($a \in T$). Every context-free language $L$ has a CNF grammar that generates $L \setminus \{\epsilon\}$ \cite{hopcroft2003automata}. Empty strings are ignored here.

\paragraph{Terms.}
An (unlabelled) binary tree on $T$ is represented by a bracketed \emph{term}. The set $\Trm$ is the smallest set containing all $a \in T$ and containing $\pr{\tau_1}{\tau_2}$ whenever $\tau_1, \tau_2 \in \Trm$. In $\pr{\tau_1}{\tau_2}$, $\tau_1$ is the left subtree and $\tau_2$ is the right subtree. The \emph{yield} of a term is $\yield(a) = a$ and $\yield(\pr{\tau_1}{\tau_2}) = \yield(\tau_1)\,\yield(\tau_2)$. Throughout the paper, we identify the derivation tree of a CNF grammar with the unlabelled term obtained by erasing non-terminal labels; if non-terminal labels are needed, for instance because two rules have the same right-hand side, \rw{1} below can push the rule used together with the deferred daughter, so that \rw{3} can annotate the pair it builds with that rule. This changes only the notation of the proofs below, and without it the results are stated up to structural equivalence.

Throughout this paper, the sentence in \Next is used as a running example.

\ex. Bill likes Mary.\label{lx:blm}

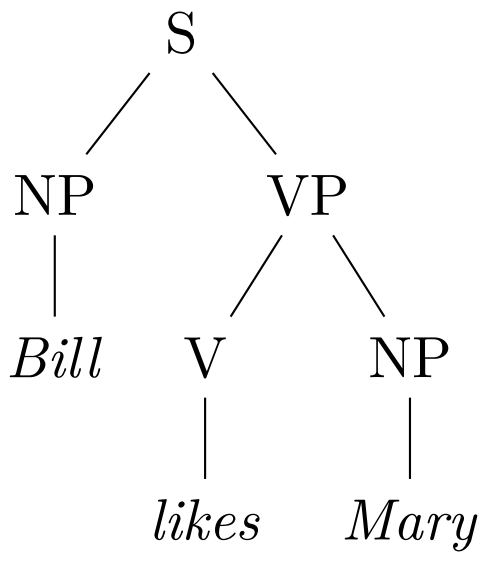
\begin{figure}[t]
\centering
\begin{forest}
 [S [NP [\w{Bill}] ] [VP [V [\w{likes}] ] [NP [\w{Mary}] ] ] ]
\end{forest}
\caption{Derivation tree for \w{Bill likes Mary} (Examples~\ref{ex:cfg} and~\ref{ex:basic}).}
\label{fig:bill-likes-mary}
\end{figure}

\begin{example}\label{ex:cfg}
Let $G_1$ have the productions $S \rightarrow \mathit{NP}\;\mathit{VP}$, $\mathit{VP} \rightarrow V\;\mathit{NP}$, $V \rightarrow \w{likes}$, $\mathit{NP} \rightarrow \w{Mary}$ and $\mathit{NP} \rightarrow \w{Bill}$. Then $S \Rightarrow \mathit{NP}\;\mathit{VP} \Rightarrow \w{Bill}\;\mathit{VP} \Rightarrow \w{Bill}\;V\;\mathit{NP} \Rightarrow \w{Bill}\;\w{likes}\;\mathit{NP} \Rightarrow \w{Bill}\;\w{likes}\;\w{Mary}$, and the unlabelled derivation tree is $\pr{\w{Bill}}{\pr{\w{likes}}{\w{Mary}}}$ (Fig.~\ref{fig:bill-likes-mary}).
\end{example}

\section{Path Grammars}\label{sec:pg}

\subsection{Rules and items}

\begin{definition}[Path grammar]\label{def:pg}
A \emph{path grammar} is a tuple $P = (N, T, S, R)$ where $N$, $T$ and $S$ are as for CFGs and $R$ is a finite set of rules of the two forms
\[
A \rightarrow [B]\,C \qquad\text{and}\qquad A \rightarrow a, \qquad A, B, C \in N,\; a \in T.
\]
In a rule $A \rightarrow [B]C$, the daughter $C$ is the \emph{path daughter}, which is expanded immediately, and $B$ is the \emph{deferred daughter}, which is stored on the stack. The path daughter is the \emph{left} daughter and the deferred daughter the \emph{right} daughter.
The \emph{underlying CFG} of $P$ is $G_P = (N, T, S, R_P)$ with
\[
R_P = \{A \rightarrow C\,B \mid (A \rightarrow [B]C) \in R\} \cup \{A \rightarrow a \mid (A \rightarrow a) \in R\}.
\]
Conversely, the \emph{canonical path grammar} of a CNF grammar $G = (N,T,S,R)$ is $P(G) = (N, T, S, P(R))$ where $P(R)$ contains $A \rightarrow [C]B$ for every $A \rightarrow BC \in R$ and $A \rightarrow a$ for every $A \rightarrow a \in R$.
\end{definition}

The two translations are mutually inverse: $G_{P(G)} = G$ and $P(G_P) = P$. Note that the deferred daughter is always the \emph{right} sister. If either daughter could be deferred, a rule deferring the left daughter would emit the right daughter's words first, and the string language would no longer match that of the underlying CFG.

The path grammar for $G_1$ of Example~\ref{ex:cfg} has the rules
\begin{equation}\label{eq:p1}
\begin{gathered}
S \rightarrow [\mathit{VP}]\,\mathit{NP},\qquad \mathit{VP} \rightarrow [\mathit{NP}]\,V,\\
V \rightarrow \w{likes},\qquad \mathit{NP} \rightarrow \w{Mary},\qquad \mathit{NP} \rightarrow \w{Bill}.
\end{gathered}
\end{equation}

Derivations operate on \emph{items} $X : \varphi$, where the \emph{stack} $X \in N^*$ holds the deferred daughters and the \emph{focus} $\varphi \in N \cup \Trm$ is either a single non-terminal still to be expanded or a completed term. We write $\epsilon$ for the empty stack, $\stk{B_1, \dots, B_n}$ for a stack with top element $B_1$, and $\stk{B, X}$ for the stack obtained by pushing $B$ onto $X$.

\subsection{Rewrite semantics}

\begin{definition}[Rewrite semantics]\label{def:rw}
Let $P = (N,T,S,R)$ be a path grammar. The labelled relations $\der{s}$ (one step, emitting the word sequence $s \in T^*$) and $\ders{s}$ (zero or more steps, emitting the concatenation of their labels) are the least relations on items satisfying:
\begin{description}
  \item[\rw{1} (expand)] if $(A \rightarrow [B]C) \in R$, then $X : A \der{\epsilon} \stk{B, X} : C$;
  \item[\rw{2} (scan)] if $(A \rightarrow a) \in R$, then $X : A \der{a} X : a$;
  \item[\rw{3} (pop)] if $\tau \in \Trm$ and $\epsilon : B \ders{s} \epsilon : \tau_B$ with $\tau_B \in \Trm$, then $\stk{B, X} : \tau \der{s} X : \pr{\tau}{\tau_B}$.
\end{description}
Explicitly, $c \ders{\epsilon} c$ for every item $c$, and if $c \der{s_1} c'$ and $c' \ders{s_2} c''$, then $c \ders{s_1 s_2} c''$. Since \rw{3} refers to $\ders{s}$, the two relations are defined simultaneously as least fixed points. A derivation of $P$ is a sequence $\epsilon : S \ders{s} \epsilon : \tau$ with $\tau \in \Trm$. The string and tree languages of $P$ are
\begin{align*}
\mathcal{L}(P) &= \{ s \mid \exists \tau \in \Trm.\; \epsilon : S \ders{s} \epsilon : \tau \},\\
\mathcal{T}(P) &= \{ \tau \in \Trm \mid \exists s.\; \epsilon : S \ders{s} \epsilon : \tau \}.
\end{align*}
\end{definition}

\rw{1} pushes the deferred right daughter and moves the focus down the path. \rw{2} emits a word. \rw{3} can apply only once the focus is a completed term, that is, once everything to the left of the deferred daughter has been built. It then derives the deferred daughter from an empty stack and attaches the result as the right sister of the current term. The sub-derivation in \rw{3} is itself a path through the deferred subtree, so a derivation is a tree of paths, each running from a node to the leftmost word below it.

\begin{proposition}[Shape of derivations]\label{prop:shape}
In every item reachable from $\epsilon : A$ the focus is either a single non-terminal or a term. \rw{1} and \rw{2} apply only to items whose focus is a non-terminal, and \rw{3} only to items whose focus is a term. Hence every derivation $\epsilon : A \ders{s} \epsilon : \tau$ consists of $k \geq 0$ applications of \rw{1} along a chain $A = C_0 \rightarrow [B_1]C_1,\ C_1 \rightarrow [B_2]C_2, \dots, C_{k-1} \rightarrow [B_k]C_k$, one application of \rw{2} with $C_k \rightarrow a$, and $k$ applications of \rw{3} popping $B_k, \dots, B_1$ in that order.
\end{proposition}

\begin{proof}
The first two claims are immediate from Definition~\ref{def:rw}. Once \rw{2} has applied the focus is a term, and no rule produces a non-terminal focus from a term focus, so from that point on only \rw{3} applies. Each application of \rw{3} removes exactly one stack element, and the derivation ends with an empty stack.
\end{proof}

\subsection{Equivalence with context-free grammars}

The main result of this section states that a path grammar builds exactly the unlabelled derivation trees of its underlying CFG, and that it emits their words in surface order.

\begin{theorem}\label{thm:equivalence}
Let $P = (N,T,S,R)$ be a path grammar, $A \in N$, $s \in T^*$ and $\tau \in \Trm$. Then
\[
\epsilon : A \ders{s} \epsilon : \tau
\quad\text{iff}\quad
\tau \text{ is an unlabelled derivation tree of } G_P \text{ with root } A \text{ and } \yield(\tau) = s.
\]
\end{theorem}

\begin{proof}
($\Leftarrow$) We show the stronger claim that $X : A \ders{s} X : \tau$ for \emph{every} stack $X$, by induction on the derivation tree $\tau$ of $G_P$. If $\tau = a$ then $(A \rightarrow a) \in R$ and $X : A \der{a} X : a$ by \rw{2}. If $\tau = \pr{\tau_1}{\tau_2}$, the root rule of $\tau$ is some $A \rightarrow C\,B$ of $G_P$, so $(A \rightarrow [B]C) \in R$, where $\tau_1$ is a tree for $C$ with yield $s_1$, $\tau_2$ is a tree for $B$ with yield $s_2$, and $s = s_1 s_2$. Then
\[
X : A \;\der{\epsilon}\; \stk{B,X} : C \;\ders{s_1}\; \stk{B,X} : \tau_1 \;\der{s_2}\; X : \pr{\tau_1}{\tau_2},
\]
by \rw{1}, the induction hypothesis for $\tau_1$ (with stack $\stk{B,X}$), and \rw{3}. The premise of \rw{3}, $\epsilon : B \ders{s_2} \epsilon : \tau_2$, is the induction hypothesis for $\tau_2$ with the empty stack.

($\Rightarrow$) For an item $c$ with stack $X = \stk{B_1,\dots,B_n}$ we say that a pair $(w, \tau)$ \emph{completes} $c$ if there are derivation trees $\tau_i$ of $G_P$ with roots $B_i$ and yields $w_i$ ($1 \leq i \leq n$) such that
\begin{itemize}
  \item if the focus of $c$ is a term $\tau_0$, then $w = w_1 \cdots w_n$;
  \item if the focus of $c$ is a non-terminal $A$, then there is also a derivation tree $\tau_0$ for $A$ with yield $w_0$, and $w = w_0 w_1 \cdots w_n$;
\end{itemize}
and, in both cases, $\tau = (\cdots\pr{\pr{\tau_0}{\tau_1}}{\tau_2}\cdots, \tau_n)$. Thus $w$ is the input not yet emitted and $\tau$ the final term once the deferred daughters have been attached. We prove by induction on the definition of $\ders{}$ (including the nested sub-derivations of \rw{3}) that
\[
c \ders{s} c' \text{ and } (w,\tau) \text{ completes } c' \quad\text{imply}\quad (s\,w, \tau) \text{ completes } c.
\]
The reflexive case is trivial. For \rw{1}, $c = X : A$ and the next item is $\stk{B,X} : C$; completing data for the latter consist of trees for $C$ and for $B$, which combine by $A \rightarrow C\,B$ into a tree for $A$ whose yield is the concatenation. For \rw{2}, the scanned word $a$ is the yield of the one-node tree licensed by $A \rightarrow a$. For \rw{3}, $c = \stk{B,X} : \tau'$ and the next item is $X : \pr{\tau'}{\tau_B}$. Applying the induction hypothesis to the sub-derivation $\epsilon : B \ders{s_1} \epsilon : \tau_B$, with the trivially completing pair $(\epsilon, \tau_B)$, shows that $\tau_B$ is a tree for $B$ with yield $s_1$. Pushing this tree onto the completing data of the next item completes $c$. Finally, $(\epsilon, \tau)$ completes $\epsilon : \tau$, so $\epsilon : A \ders{s} \epsilon : \tau$ yields that $(s, \tau)$ completes $\epsilon : A$, i.e.\ $\tau$ is a tree for $A$ with yield $s$.
\end{proof}

\begin{corollary}[Weak and structural equivalence]\label{cor:weak}
For every path grammar $P$, $\mathcal{L}(P) = \mathcal{L}(G_P)$ and $\mathcal{T}(P)$ is the unlabelled tree language of $G_P$. For every CNF grammar $G$, $\mathcal{L}(P(G)) = \mathcal{L}(G)$ and $\mathcal{T}(P(G))$ is the unlabelled tree language of $G$. Hence path grammars generate exactly the ($\epsilon$-free) context-free languages.
\end{corollary}

\begin{corollary}[Incrementality]\label{cor:incremental}
In every derivation $\epsilon : S \ders{s} \epsilon : \tau$ the emitted sequence $s$ equals $\yield(\tau)$. Every word is emitted exactly once, by \rw{2}, and in surface order. Moreover, every item $\stk{B_1,\dots,B_n} : \varphi$ of a derivation determines the \emph{partial term} $(\cdots\pr{\pr{\varphi}{B_1}}{B_2}\cdots, B_n)$, whose open leaves are the non-terminals $\varphi$ (if $\varphi \in N$) and $B_1,\dots,B_n$, and the final term $\tau$ is obtained from it by replacing each open leaf with a subtree. For an item inside the sub-derivation of an \rw{3} step, the same holds after plugging its partial term into the open leaf $B$ of the enclosing item. Thus at every point of a derivation, including inside nested sub-derivations, the words emitted so far form a connected prefix of the final tree whose open right frontier is given by the stack (together with the stacks of any enclosing items).
\end{corollary}

\begin{proof}
The equality $s = \yield(\tau)$ is immediate from Theorem~\ref{thm:equivalence}. Because \rw{2} is the only rule that emits a terminal and \rw{3} concatenates the emissions of its sub-derivation in left-to-right order, every word in $\yield(\tau)$ is emitted once and in surface order. For the final claim, the completion invariant in the proof of Theorem~\ref{thm:equivalence} states exactly this: if $(w,\tau)$ completes an item $c$, then $\tau = (\cdots\pr{\pr{\tau_0}{\tau_1}}{\tau_2}\cdots, \tau_n)$, where $\tau_0$ is the focus or a tree derived from it and $\tau_i$ is a tree derived from $B_i$, i.e.\ $\tau$ arises from the partial term of $c$ by replacing its open leaves with subtrees. For an item inside the sub-derivation of an \rw{3} step on $\stk{B,X} : \tau'$, the sub-derivation ends in a term $\tau_B$ that becomes the right child of $\tau'$, so plugging the inner partial term into the open leaf $B$ yields a partial term of the enclosing item, and the claim follows by induction on the nesting depth.
\end{proof}

Corollary~\ref{cor:weak} and Corollary~\ref{cor:incremental}, including the composition with enclosing items for nested sub-derivations, are mechanised (Appendix~\ref{app:coq}).

\begin{remark}\label{rem:pda}
Proposition~\ref{prop:shape} and Theorem~\ref{thm:equivalence} show that the basic formalism adds no expressive power to CFGs. Flattening the sub-derivations of \rw{3} into a single control stack turns a path-grammar derivation into a top-down, left-to-right (leftmost) derivation of $G_P$, i.e.\ the computation of the standard predictive pushdown automaton for $G_P$ \cite{hopcroft2003automata}. The mechanisation makes this flattening precise and proves the resulting stack machine equivalent to Definition~\ref{def:rw} (Appendix~\ref{app:coq}). The value of the formalism lies in its explicit item structure: the stack records which constituents are predicted, the focus records how far the current path has progressed, and Section~\ref{sec:epg} uses this separation to state displacement and adjunction directly as local rewrite rules.
\end{remark}

\section{Extended Path Grammars}\label{sec:epg}

Natural languages display \emph{displacement}, as in the topicalised sentence \ref{lx:topic}, where the object precedes the subject, and \emph{non-local adjunction}, as in the relative clause in \ref{lx:rel}.

\ex. Bill, Mary likes.\label{lx:topic}

\ex. The man who Mary saw laughed.\label{lx:rel}

\noindent Dynamic Syntax treats the former with \emph{unfixed nodes}: the fronted constituent is built first and is later merged into its canonical position. It treats the latter with \emph{LINK} transitions, which start a new tree that shares a term with its host \cite{kempson2001dynamic,cann2005dynamics}. We add counterparts of both mechanisms to path grammars. For displacement we use slashed categories in the style of GPSG \cite{gazdar1985gpsg}, which in addition carry the term built for the fronted constituent.

\subsection{Slashed categories and LINK structures}

\begin{definition}[Extended path grammar]\label{def:epg}
An \emph{extended path grammar} is a tuple $E = (N, T, S, R, \mathit{TOP}, \mathit{LK})$, where $(N,T,S,R)$ is a path grammar, $\mathit{TOP} \subseteq N \times N$ is a finite set of \emph{fronting licences}, where $(A, D) \in \mathit{TOP}$ allows a $D$ to be fronted out of an $A$, and $\mathit{LK}$ is a finite set of \emph{LINK rules} $A \rightarrow [\LINK{D}{C}]\,B$ with $A, B, C, D \in N$. Such a rule says that an $A$ may consist of a $B$ followed by a $C$ that is built as a separate, linked tree and that contains a $D$-gap filled by a copy of the $B$.
\end{definition}

Terms are extended with a constructor for linked trees: if $\tau \in \Trm$ then $\Lk{\tau} \in \Trm$. Items now range over the following \emph{stack symbols} and \emph{foci}:
\begin{itemize}
  \item plain categories $A \in N$;
  \item \emph{slashed categories} $\slc{A}{D}{\alpha}$ with $A, D \in N$ and $\alpha \in \Trm$: an $A$ that contains a $D$-gap, together with the term $\alpha$ that will fill the gap;
  \item pending \emph{LINK sites} $\LINK{D}{C}$ (stack symbols only);
  \item completed terms $\tau \in \Trm$ (foci only).
\end{itemize}
The annotation $\alpha$ of a slashed category plays no role in deciding which rule applies. Only the category $A/D$ matters, and there are finitely many such categories.

\begin{definition}[Extended rewrite semantics]\label{def:erw}
The relations $\der{s}$ and $\ders{s}$ of an extended path grammar are the least relations satisfying \rw{1}--\rw{3} (with \rw{1} and \rw{2} restricted to plain foci, and \rw{3} applying to plain and slashed stack symbols alike) together with:
\begin{description}
  \item[\rw{4} (slash introduction)] if $(A, D) \in \mathit{TOP}$ and $\epsilon : D \ders{s} \epsilon : \alpha$ with $\alpha \in \Trm$, then $X : A \der{s} X : \slc{A}{D}{\alpha}$;
  \item[\rw{5a} (slash to deferred daughter)] if $(A \rightarrow [B]C) \in R$, then $X : \slc{A}{D}{\alpha} \der{\epsilon} \stk{\slc{B}{D}{\alpha}, X} : C$;
  \item[\rw{5b} (slash to path daughter)] if $(A \rightarrow [B]C) \in R$, then $X : \slc{A}{D}{\alpha} \der{\epsilon} \stk{B, X} : \slc{C}{D}{\alpha}$;
  \item[\rw{6} (slash elimination)] $X : \slc{D}{D}{\alpha} \der{\epsilon} X : \alpha$;
  \item[\rw{7} (LINK introduction)] if $(A \rightarrow [\LINK{D}{C}]B) \in \mathit{LK}$, then $X : A \der{\epsilon} \stk{\LINK{D}{C}, X} : B$;
  \item[\rw{8} (LINK resolution)] if $\tau \in \Trm$ and $\epsilon : \slc{C}{D}{\tau} \ders{s} \epsilon : \tau_C$ with $\tau_C \in \Trm$, then $\stk{\LINK{D}{C}, X} : \tau \der{s} X : \pr{\tau}{\Lk{\tau_C}}$.
\end{description}
$\mathcal{L}(E)$ and $\mathcal{T}(E)$ are defined as in Definition~\ref{def:rw}.
\end{definition}

\rw{4} builds the fronted constituent first and emits its words, then continues with an $A$ that is missing a $D$. \rw{5a} and \rw{5b} pass the gap down to exactly one daughter. Slashed foci are never rewritten by \rw{1} or \rw{2}, so every slashed category contains exactly one gap. \rw{6} closes the gap by inserting the filler's term $\alpha$ \emph{in situ} without emitting any words. This is the counterpart of resolving an unfixed node by Merge: the final term contains the fronted constituent in its canonical position, and no trace is needed. \rw{7} and \rw{8} are the counterpart of the LINK transition. The host $B$ is built first. Its completed term $\tau$ then becomes the filler of a $D$-gap inside the linked $C$, which is built from an empty stack and attached as a linked tree.

Two consequences of the definition are linguistically relevant. First, slashes are propagated only through rules of $R$, never through LINK rules, and \rw{8} starts the linked tree with a fresh gap. A fronted constituent therefore cannot be associated with a gap inside a linked adjunct, which mirrors the complex-NP island for relative clauses. The restriction is in fact stronger than the island constraint. Since \rw{7} applies only to plain categories, a slash cannot pass through the host of a LINK rule either, so extraction from the host noun phrase itself, for instance from a complement of its head noun, is also excluded. Allowing the slash to pass to the host would require an additional propagation rule and a corresponding production in the grammar $\Gflat_E$ of Theorem~\ref{thm:epg-cf}; we leave this extension aside. Second, in an extended derivation the emitted sequence and the yield of the final term differ in a controlled way: the filler of \rw{4} is emitted at its surface position but appears in the term at the gap, and the host copy introduced by \rw{8} appears in the term without being emitted a second time.

\subsection{Extended path grammars are weakly context-free}

\begin{theorem}\label{thm:epg-cf}
For every extended path grammar $E = (N,T,S,R,\mathit{TOP},\mathit{LK})$, $\mathcal{L}(E)$ is context-free. More precisely, $\mathcal{L}(E) = \mathcal{L}(\Gflat_E)$ for the CFG $\Gflat_E$ with non-terminals $N \cup \{A/D \mid A, D \in N\}$, start symbol $S$, and productions
\[
\begin{array}{@{}ll@{}}
A \rightarrow C\,B & \text{for } (A \rightarrow [B]C) \in R,\\
A/D \rightarrow C\;B/D \text{ and } A/D \rightarrow C/D\;B & \text{for } (A \rightarrow [B]C) \in R \text{ and } D \in N,\\
A \rightarrow a & \text{for } (A \rightarrow a) \in R,\\
A \rightarrow D\;A/D & \text{for } (A, D) \in \mathit{TOP},\\
A \rightarrow B\;C/D & \text{for } (A \rightarrow [\LINK{D}{C}]B) \in \mathit{LK},\\
D/D \rightarrow \epsilon & \text{for } D \in N.
\end{array}
\]
\end{theorem}

\begin{proof}
Map every stack symbol and focus to a category of $\Gflat_E$ by erasing annotations: $A \mapsto A$, $\slc{A}{D}{\alpha} \mapsto A/D$ and $\LINK{D}{C} \mapsto C/D$. The proof follows that of Theorem~\ref{thm:equivalence} with string yields only. For the inclusion $\mathcal{L}(\Gflat_E) \subseteq \mathcal{L}(E)$, one shows by induction on $\Gflat_E$-derivations that $A \Rightarrow^* w$ implies $X : A \ders{w} X : \tau$ for some $\tau$ and every $X$, and that $A/D \Rightarrow^* w$ implies $X : \slc{A}{D}{\alpha} \ders{w} X : \tau$ for some $\tau$, for every $X$ and \emph{every} filler $\alpha$. Each production corresponds to one of \rw{1}--\rw{8}. Quantifying over all fillers is what makes the LINK case go through, because there the filler is the host's term. For the converse, the \emph{pending categories} of an item are its focus category, if the focus is not a term, followed by the categories of its stack. As in the proof of Theorem~\ref{thm:equivalence}, induction on the definition of $\ders{}$ shows that $c \ders{s} c'$ and $\text{pending}(c') \Rightarrow^* w$ in $\Gflat_E$ imply $\text{pending}(c) \Rightarrow^* s\,w$. Each rewrite rule is matched by the production listed for it, and \rw{6} by $D/D \rightarrow \epsilon$. Applied to $\epsilon : S \ders{s} \epsilon : \tau$ this gives $S \Rightarrow^* s$. The full proof is mechanised (Appendix~\ref{app:coq}).
\end{proof}

\begin{corollary}\label{cor:epg-cf}
Extended path grammars generate exactly the ($\epsilon$-free) context-free languages, and for a fixed grammar, membership $s \in \mathcal{L}(E)$ can be decided in time $O(|s|^3)$, e.g.\ by applying Earley's algorithm \cite{earley1970efficient}, with the standard treatment of nullable categories, or the CYK algorithm after eliminating $\epsilon$-productions \cite{hopcroft2003automata}, to $\Gflat_E$, whose size is $O(|R| \cdot |N| + |\mathit{TOP}| + |\mathit{LK}| + |N|)$.
\end{corollary}

\begin{proof}
By Theorem~\ref{thm:epg-cf}, $\mathcal{L}(E) = \mathcal{L}(\Gflat_E)$. Every production of $\Gflat_E$ for a plain category either emits a terminal or has at least one plain daughter, so no plain category derives $\epsilon$ and $\mathcal{L}(E)$ is $\epsilon$-free; conversely, every $\epsilon$-free context-free language is generated by taking $\mathit{TOP} = \mathit{LK} = \emptyset$ (Corollary~\ref{cor:weak}). Both facts are mechanised (Appendix~\ref{app:coq}). The recognition bound follows from the cited algorithms applied to $\Gflat_E$.
\end{proof}

As in GPSG \cite{gazdar1985gpsg}, slash categories leave weak generative capacity unchanged. What changes is the structure assigned to a sentence. The terms in $\mathcal{T}(E)$ place fillers in their canonical positions and share host terms with linked trees, so the yield of the final term is in general not the emitted string. For example, the term built for \ref{lx:topic} in Example~\ref{ex:topic} has yield \w{Mary likes Bill}, whereas the emitted string is \w{Bill Mary likes}. This is the sense in which the extensions are linguistically meaningful, and Section~\ref{sec:epg-trees} characterises exactly the terms that extended path grammars build.

The in-situ placement matters for phenomena that are sensitive to the canonical position of a fronted constituent, such as binding. In \Next, the reflexive must be bound by \w{John}.

\ex. Himself, John likes.\label{lx:refl}

\noindent With the fronting licence of Example~\ref{ex:topic} and the rules $\mathit{NP} \rightarrow \w{himself}$ and $\mathit{NP} \rightarrow \w{John}$, the term built for \ref{lx:refl} is $\pr{\w{John}}{\pr{\w{likes}}{\w{himself}}}$. In this term \w{John} c-commands the reflexive, so a binding condition stated in terms of c-command can be checked directly on the term. In a filler--gap analysis, the fronted reflexive is not c-commanded by its antecedent, and the condition has to be stated with respect to the gap or checked after reconstruction.

\subsection{The structures built by extended path grammars}\label{sec:epg-trees}

Theorem~\ref{thm:epg-cf} concerns strings only. To characterise the terms that extended path grammars build, we lift the derivation trees of $\Gflat_E$ to terms in which every gap is filled by its filler and every LINK gap by a copy of its host.

\begin{definition}[Filled derivations]\label{def:filled}
Let $E = (N,T,S,R,\mathit{TOP},\mathit{LK})$ be an extended path grammar. The judgements $A \Vdash_s \tau$ and $\slc{A}{D}{\alpha} \Vdash_s \tau$, with $A, D \in N$, $s \in T^*$ and $\alpha, \tau \in \Trm$, are the least relations closed under the following rules, where $s_1 s_2$ is the concatenation of $s_1$ and $s_2$:
\begin{description}
  \item[(F1)] if $(A \rightarrow a) \in R$, then $A \Vdash_a a$;
  \item[(F2)] if $(A \rightarrow [B]C) \in R$, $C \Vdash_{s_1} \tau_1$ and $B \Vdash_{s_2} \tau_2$, then $A \Vdash_{s_1 s_2} \pr{\tau_1}{\tau_2}$;
  \item[(F3)] if $(A, D) \in \mathit{TOP}$, $D \Vdash_{s_1} \alpha$ and $\slc{A}{D}{\alpha} \Vdash_{s_2} \tau$, then $A \Vdash_{s_1 s_2} \tau$;
  \item[(F4)] if $(A \rightarrow [\LINK{D}{C}]B) \in \mathit{LK}$, $B \Vdash_{s_1} \tau_1$ and $\slc{C}{D}{\tau_1} \Vdash_{s_2} \tau_2$, then $A \Vdash_{s_1 s_2} \pr{\tau_1}{\Lk{\tau_2}}$;
  \item[(F5)] if $(A \rightarrow [B]C) \in R$, $C \Vdash_{s_1} \tau_1$ and $\slc{B}{D}{\alpha} \Vdash_{s_2} \tau_2$, then $\slc{A}{D}{\alpha} \Vdash_{s_1 s_2} \pr{\tau_1}{\tau_2}$;
  \item[(F6)] if $(A \rightarrow [B]C) \in R$, $\slc{C}{D}{\alpha} \Vdash_{s_1} \tau_1$ and $B \Vdash_{s_2} \tau_2$, then $\slc{A}{D}{\alpha} \Vdash_{s_1 s_2} \pr{\tau_1}{\tau_2}$;
  \item[(F7)] $\slc{D}{D}{\alpha} \Vdash_{\epsilon} \alpha$.
\end{description}
\end{definition}

The rules follow the productions of $\Gflat_E$ in Theorem~\ref{thm:epg-cf}, and $s$ is the yield of the underlying $\Gflat_E$-derivation tree. The term $\tau$ is obtained from that tree, with labels erased, as follows: the subtree of the fronted $D$ in a production $A \rightarrow D\;A/D$ is moved to the empty leaf introduced by the matching $D/D \rightarrow \epsilon$; the empty leaf in the subtree of a linked $C/D$ is replaced by a copy of the host $B$; and that $C/D$ subtree is marked as a linked tree. Since (F5) and (F6) each pass the slash to exactly one premise, every derivation of $\slc{A}{D}{\alpha} \Vdash_s \tau$ uses (F7) exactly once, so $\alpha$ is placed at exactly one gap.

\begin{theorem}\label{thm:epg-trees}
Let $E$ be an extended path grammar, $A, D \in N$, $s \in T^*$ and $\alpha, \tau \in \Trm$. Then $\epsilon : A \ders{s} \epsilon : \tau$ if and only if $A \Vdash_s \tau$, and $\epsilon : \slc{A}{D}{\alpha} \ders{s} \epsilon : \tau$ if and only if $\slc{A}{D}{\alpha} \Vdash_s \tau$. In particular, $\mathcal{T}(E) = \{\tau \mid S \Vdash_s \tau \text{ for some } s\}$.
\end{theorem}

\begin{proof}
The proof follows that of Theorem~\ref{thm:equivalence}. ($\Leftarrow$) By induction on the derivation of the judgement, one shows that $X : A \ders{s} X : \tau$ and $X : \slc{A}{D}{\alpha} \ders{s} X : \tau$ for every stack $X$. Rule (F1) is realised by \rw{2}; (F2) by \rw{1}, the induction hypothesis for $C$ and \rw{3}; (F3) by \rw{4}, whose premise is the induction hypothesis for $D$ with the empty stack, followed by the induction hypothesis for $\slc{A}{D}{\alpha}$; (F4) by \rw{7}, the induction hypothesis for $B$ and \rw{8}; (F5) by \rw{5a}, the induction hypothesis for $C$ and \rw{3}; (F6) by \rw{5b}, the induction hypothesis for $\slc{C}{D}{\alpha}$ and \rw{3}; and (F7) by \rw{6}.

($\Rightarrow$) For an item $c$ with stack $\stk{\sigma_1, \dots, \sigma_n}$, say that $(w, \tau)$ \emph{completes} $c$ if there are terms $\rho_0, \dots, \rho_n$ and strings $w_0, \dots, w_n$ with $w = w_0 w_1 \cdots w_n$ and $\tau = \rho_n$, such that the following hold. If the focus of $c$ is a term, then $\rho_0$ is that term and $w_0 = \epsilon$; if it is $A$ or $\slc{A}{D}{\alpha}$, then $A \Vdash_{w_0} \rho_0$ or $\slc{A}{D}{\alpha} \Vdash_{w_0} \rho_0$, respectively. For $1 \leq i \leq n$, $\rho_i = \pr{\rho_{i-1}}{\tau_i}$, where $B \Vdash_{w_i} \tau_i$ if $\sigma_i = B$, $\slc{B}{D}{\alpha} \Vdash_{w_i} \tau_i$ if $\sigma_i = \slc{B}{D}{\alpha}$, and $\tau_i = \Lk{\tau'_i}$ with $\slc{C}{D}{\rho_{i-1}} \Vdash_{w_i} \tau'_i$ if $\sigma_i = \LINK{D}{C}$. In the last case the gap of the linked tree is filled by the term accumulated to the left of the LINK site, which is the host. By induction on the definition of $\ders{}$, including the sub-derivations of \rw{3}, \rw{4} and \rw{8}, $c \ders{s} c'$ and $(w, \tau)$ completes $c'$ imply that $(s\,w, \tau)$ completes $c$. Each rewrite rule is matched by the corresponding rule of Definition~\ref{def:filled}: \rw{1} by (F2), \rw{2} by (F1), \rw{4} by (F3), \rw{5a} and \rw{5b} by (F5) and (F6), \rw{6} by (F7), \rw{7} by (F4), and \rw{3} and \rw{8} by the induction hypothesis for their sub-derivations. Since $(\epsilon, \tau)$ completes $\epsilon : \tau$, the claim follows. The full proof is mechanised (Appendix~\ref{app:coq}).
\end{proof}

For example, Theorem~\ref{thm:epg-trees} confirms that the term built for \ref{lx:refl} is $\pr{\w{John}}{\pr{\w{likes}}{\w{himself}}}$: the only judgement for $S$ with emitted string \w{himself John likes} uses (F3) with filler \w{himself} and places it at the object gap by (F5) and (F7).

The completion relation in the proof of Theorem~\ref{thm:epg-trees} also extends the incrementality result of Corollary~\ref{cor:incremental} to extended derivations, with one qualification. The \emph{partial term} of an item $\stk{\sigma_1, \dots, \sigma_n} : \varphi$ is $(\cdots\pr{\pr{\varphi}{\sigma_1}}{\sigma_2}\cdots, \sigma_n)$, whose open leaves are $\varphi$ (if it is not a term) and the stack symbols $\sigma_1, \dots, \sigma_n$.

\begin{corollary}[Incrementality with pending fillers]\label{cor:epg-incremental}
Let $\epsilon : S \ders{s} \epsilon : \tau$ be a derivation of an extended path grammar. For every item of the derivation, $\tau$ arises from the partial term of the item by replacing each open leaf with a subtree: a plain category $B$ with a term $\tau_B$ such that $B \Vdash_{w} \tau_B$; a slashed category $\slc{B}{D}{\alpha}$ with a term in which the pending filler $\alpha$ occupies the unique gap; and a LINK site $\LINK{D}{C}$ with a linked tree whose gap holds a copy of the term to the left of the site. For items inside a nested sub-derivation of \rw{3} or \rw{8}, the same holds after plugging the inner partial term into the open leaf of the enclosing item, as in Corollary~\ref{cor:incremental}. For items inside the sub-derivation of an \rw{4} step, the inner partial term describes the filler under construction; once completed, the filler is placed at the gap inside the subtree that replaces the open leaf $A$ of the enclosing item. Hence at every point of the derivation, the words emitted so far form a connected partial tree, except for pending fillers: each is held by the slashed category that will place it or, while still under construction, by the \rw{4} step that introduces that category.
\end{corollary}

\begin{proof}
Apply the completion invariant from the proof of Theorem~\ref{thm:epg-trees} to the item and the final item $\epsilon : \tau$. For items inside sub-derivations of \rw{3} and \rw{8}, argue by induction on the nesting depth as in the proof of Corollary~\ref{cor:incremental}; for items inside the sub-derivation of \rw{4}, use rule (F3), which places the completed filler at the gap of the slashed category. The uniqueness of the gap follows from the observation after Definition~\ref{def:filled}.
\end{proof}

\begin{remark}
\label{rem:unfixed}Corollary~\ref{cor:epg-incremental} makes precise the sense in which extended partial trees are connected: a pending filler is not yet attached, but the slashed category that carries it is, and the filler is guaranteed a unique attachment site below it. Pending fillers thus play the role of the unfixed nodes of Dynamic Syntax \cite{kempson2001dynamic,cann2005dynamics}. A stronger notion of connectedness would attach the filler as an unfixed daughter of its slashed category as soon as \rw{4} applies, as \emph{*Adjunction} does in Dynamic Syntax, so that the partial tree is connected throughout; we leave this refinement for future work.
\end{remark}

Copying the whole host can make the structure built diverge sharply from the string heard, even when the string language is regular. To measure this, extend $\yield$ to linked trees by $\yield(\Lk{\tau}) = \yield(\tau)$.

\begin{corollary}\label{cor:doubling}
Let $E$ have the rules $S \rightarrow \w{a}$, $S \rightarrow [\LINK{S}{R}]\,S$, $R \rightarrow [S]\,R'$ and $R' \rightarrow \w{r}$. Then $\mathcal{L}(E) = \{\w{a}\,\w{r}^n \mid n \geq 0\}$, and each string $\w{a}\,\w{r}^n$ has exactly one term, $\tau_n$, where $\tau_0 = \w{a}$ and $\tau_{n+1} = \pr{\tau_n}{\Lk{\pr{\w{r}}{\tau_n}}}$. The yield of $\tau_n$ contains exactly $2^n$ occurrences of \w{a}. Erasing \w{r}, these yields form the language $\{\w{a}^{2^n} \mid n \geq 0\}$, which is not semilinear and therefore not a multiple context-free language \cite{vijayshanker1987characterizing,seki1991multiple}.
\end{corollary}

\begin{proof}
By Theorem~\ref{thm:epg-trees}, the only judgements for $S$ are $S \Vdash_{\w{a}} \w{a}$ by (F1) and, for each judgement $S \Vdash_{s} \tau$, the judgement $S \Vdash_{s\,\w{r}} \pr{\tau}{\Lk{\pr{\w{r}}{\tau}}}$ by (F4), whose premise for the linked clause is $\slc{R}{S}{\tau} \Vdash_{\w{r}} \pr{\w{r}}{\tau}$ by (F5), (F1) and (F7). Since these are the only judgements, induction on $n$ shows that the emitted strings are exactly $\w{a}\,\w{r}^n$ and that the only term for $\w{a}\,\w{r}^n$ is $\tau_n$. If $\yield(\tau_n) = w$, then $\tau_{n+1}$ has yield $w\,\w{r}\,w$, so induction on $n$ gives $2^n$ occurrences of \w{a}. For the last step, a semilinear subset of $\mathbb{N}$ is a finite union of sets of the form $\{c + k_1 p_1 + \dots + k_j p_j \mid k_1, \dots, k_j \geq 0\}$, and every such union is ultimately periodic. The set $\{2^n \mid n \geq 0\}$ is not: for any $N$ and period $p > 0$, a power of two $m$ with $m \geq N$ and $m > p$ is in the set, but $m + p$ lies strictly between $m$ and $2m$ and is not. So $\{\w{a}^{2^n}\}$ has no semilinear Parikh image, and multiple context-free languages are semilinear. Everything except this last appeal to semilinearity is mechanised (Appendix~\ref{app:coq}), including the uniqueness of $\tau_n$ and the failure of ultimate periodicity.
\end{proof}

Recognition remains cubic (Corollary~\ref{cor:epg-cf}), but the explicit term for $\w{a}\,\w{r}^n$ has size exponential in $n$, so a polynomial representation must share the copied host rather than duplicate it. The grammar of Corollary~\ref{cor:doubling} is the skeleton of stacked relative clauses: each new relative clause receives a copy of the whole host, including the relative clauses already attached to it. Copying only the head of the host would avoid this growth. Which of the two choices is linguistically appropriate is a question we leave open.

\section{Path Grammar derivations for English sentences}\label{sec:examples}

In the derivations below, an item followed by a parenthesised justification is one step. Sub-derivations required by \rw{3}, \rw{4} and \rw{8} are displayed separately, before the step that uses them.

\subsection{A transitive clause}

\begin{example}\label{ex:basic}
With the rules~\eqref{eq:p1}, the deferred $\mathit{VP}$ is derived as follows:
{\small
\begin{alignat*}{2}
\epsilon : \mathit{VP}
  &\der{\epsilon} \stk{\mathit{NP}} : V             &&\quad (\rw{1},\ \mathit{VP} \rightarrow [\mathit{NP}]V)\\
  &\der{\w{likes}} \stk{\mathit{NP}} : \w{likes}    &&\quad (\rw{2})\\
  &\der{\w{Mary}} \epsilon : \pr{\w{likes}}{\w{Mary}} &&\quad (\rw{3},\ \text{using } \epsilon : \mathit{NP} \der{\w{Mary}} \epsilon : \w{Mary})
\end{alignat*}}%
and the main derivation is
{\small
\begin{alignat*}{2}
\epsilon : S
  &\der{\epsilon} \stk{\mathit{VP}} : \mathit{NP}           &&\quad (\rw{1},\ S \rightarrow [\mathit{VP}]\mathit{NP})\\
  &\der{\w{Bill}} \stk{\mathit{VP}} : \w{Bill}     &&\quad (\rw{2})\\
  &\der{\w{likes}\,\w{Mary}} \epsilon : \pr{\w{Bill}}{\pr{\w{likes}}{\w{Mary}}} &&\quad (\rw{3}).
\end{alignat*}}%
Hence $\epsilon : S \ders{\w{Bill}\,\w{likes}\,\w{Mary}} \epsilon : \pr{\w{Bill}}{\pr{\w{likes}}{\w{Mary}}}$. The words are emitted in surface order, and the term is the tree of Fig.~\ref{fig:bill-likes-mary}, as Theorem~\ref{thm:equivalence} predicts. After the second step, the item $\stk{\mathit{VP}} : \w{Bill}$ already records a connected partial tree in which \w{Bill} is the subject and a $\mathit{VP}$ is predicted to its right.
\end{example}

\subsection{Topicalisation with slashed categories}

\begin{figure}[t]
\centering
\begin{forest}
[S
  [NP [\w{Mary}] ]
  [VP [V [\w{likes}] ] [NP [\w{Bill}, draw, rounded corners, dashed] ] ]
]
\end{forest}
\caption{Term built for \w{Bill, Mary likes} (Example~\ref{ex:topic}), drawn with the categories of the rules used; terms themselves are unlabelled. The dashed node is the filler, emitted first and placed at the gap by \rw{6}.}
\label{fig:topic}
\end{figure}
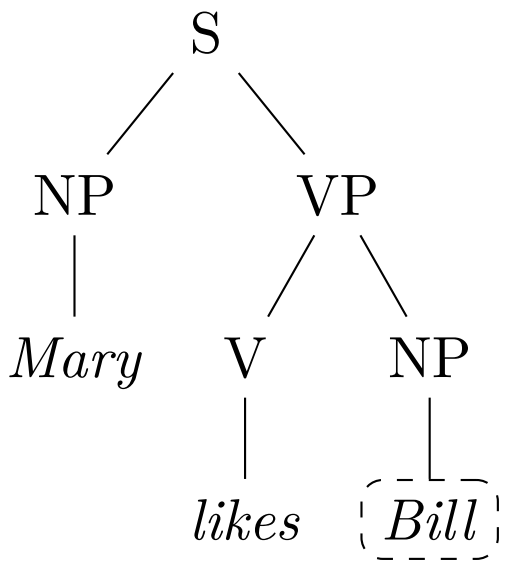

\begin{example}\label{ex:topic}
Add the fronting licence $(S, \mathit{NP}) \in \mathit{TOP}$ to the rules~\eqref{eq:p1} and consider \ref{lx:topic}. Inside the deferred $\mathit{VP}$ the gap is passed to the deferred object with \rw{5a} and eliminated with \rw{6}:
{\small
\begin{alignat*}{2}
\epsilon : \slc{\mathit{VP}}{\mathit{NP}}{\w{Bill}}
  &\der{\epsilon} \stk{\slc{\mathit{NP}}{\mathit{NP}}{\w{Bill}}} : V     &&\quad (\rw{5a},\ \mathit{VP} \rightarrow [\mathit{NP}]V)\\
  &\der{\w{likes}} \stk{\slc{\mathit{NP}}{\mathit{NP}}{\w{Bill}}} : \w{likes} &&\quad (\rw{2})\\
  &\der{\epsilon} \epsilon : \pr{\w{likes}}{\w{Bill}}   &&\quad (\rw{3})
\end{alignat*}}%
where the premise of the final \rw{3} step is $\epsilon : \slc{\mathit{NP}}{\mathit{NP}}{\w{Bill}} \der{\epsilon} \epsilon : \w{Bill}$, by \rw{6}.
The main derivation is
{\small
\begin{alignat*}{2}
\epsilon : S
  &\der{\w{Bill}} \epsilon : \slc{S}{\mathit{NP}}{\w{Bill}}     &&\quad (\rw{4},\ \text{using } \epsilon : \mathit{NP} \der{\w{Bill}} \epsilon : \w{Bill})\\
  &\der{\epsilon} \stk{\slc{\mathit{VP}}{\mathit{NP}}{\w{Bill}}} : \mathit{NP}    &&\quad (\rw{5a},\ S \rightarrow [\mathit{VP}]\mathit{NP})\\
  &\der{\w{Mary}} \stk{\slc{\mathit{VP}}{\mathit{NP}}{\w{Bill}}} : \w{Mary} &&\quad (\rw{2})\\
  &\der{\w{likes}} \epsilon : \pr{\w{Mary}}{\pr{\w{likes}}{\w{Bill}}} &&\quad (\rw{3}).
\end{alignat*}}%
The emitted sequence is \w{Bill Mary likes}, and the resulting term is the tree of Fig.~\ref{fig:topic}, in which \w{Bill} occupies the object position. The filler is built once, when it is heard, and is carried in the slash annotation until the gap is reached. At no point does the derivation backtrack over the subject.\footnote{The fronting licence also allows a vacuous derivation of \w{Bill likes Mary}, in which \rw{5b} passes the gap to the subject position, so that the filler is fronted from the position it already occupies. As in GPSG, such derivations can be excluded by an additional condition on \rw{5b}, or accepted as spurious ambiguity.}
\end{example}

\subsection{Relative clauses with LINK}

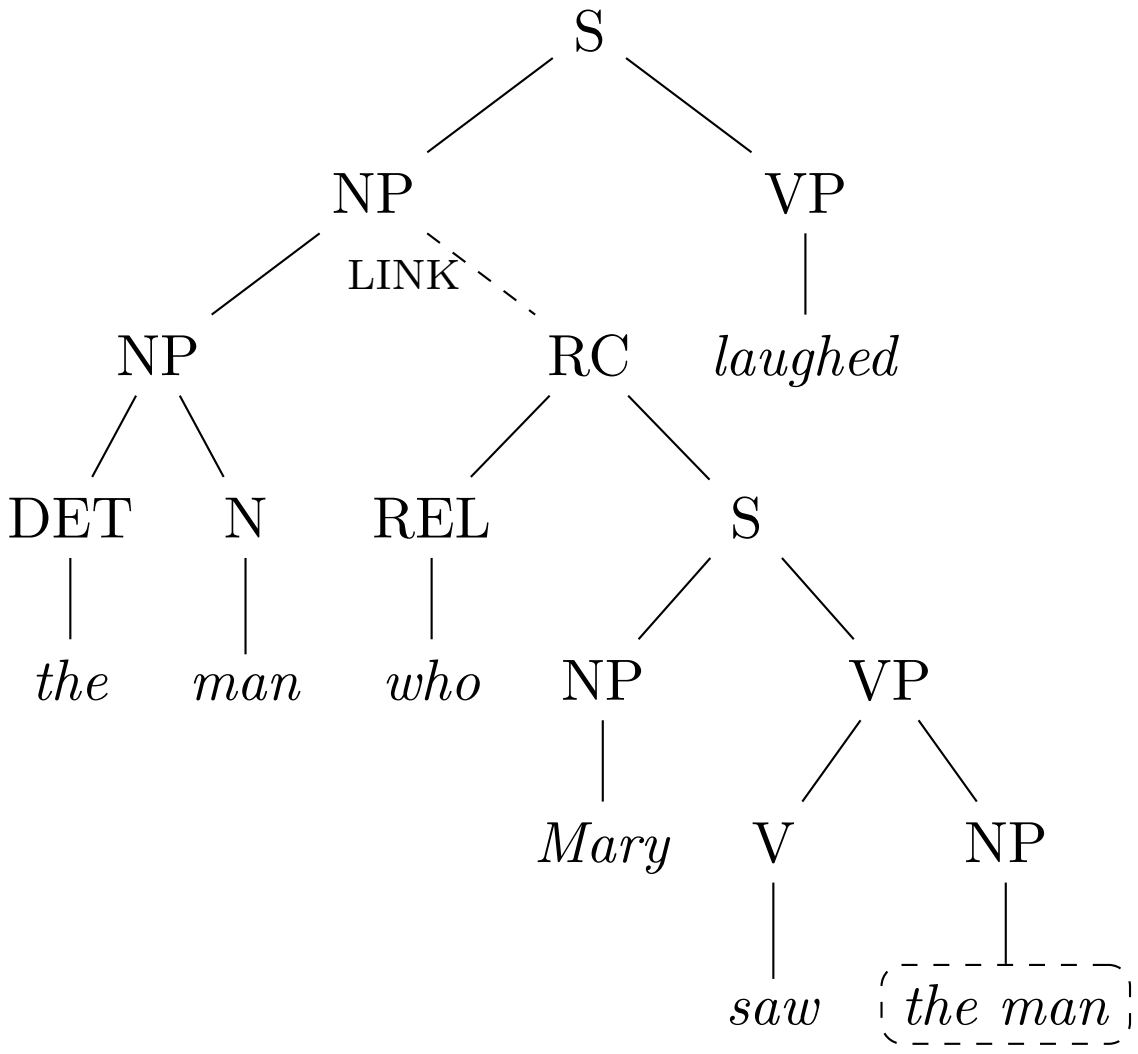
\begin{figure}[t]
\centering
\begin{forest}
[S
  [NP
    [NP [DET [\w{the}] ] [N [\w{man}] ] ]
    [RC, edge=dashed, edge label={node[midway,left,font=\scriptsize]{LINK}}
      [REL [\w{who}] ]
      [S
        [NP [\w{Mary}] ]
        [VP [V [\w{saw}] ] [NP [\w{the man}, draw, rounded corners, dashed] ] ]
      ]
    ]
  ]
  [VP [\w{laughed}] ]
]
\end{forest}
\caption{Term built for \w{the man who Mary saw laughed} (Example~\ref{ex:link}), drawn with the categories of the rules used. The dashed edge marks the LINK relation and the dashed node the copy of the host introduced by \rw{8}.}
\label{fig:link}
\end{figure}

\begin{example}\label{ex:link}
Consider \ref{lx:rel} with the rules
\[
\begin{array}{@{}l@{\qquad}l@{\qquad}l@{}}
S \rightarrow [\mathit{VP}]\,\mathit{NP} & \mathit{NP} \rightarrow [N]\,\mathit{DET} & \mathit{RC} \rightarrow [S]\,\mathit{REL}\\
\mathit{VP} \rightarrow [\mathit{NP}]\,V & \mathit{DET} \rightarrow \w{the} & \mathit{REL} \rightarrow \w{who}\\
\mathit{VP} \rightarrow \w{laughed} & N \rightarrow \w{man} & \mathit{NP} \rightarrow \w{Mary}\\
V \rightarrow \w{saw} & &
\end{array}
\]
and the LINK rule $\mathit{NP} \rightarrow [\LINK{\mathit{NP}}{\mathit{RC}}]\,\mathit{NP}$ in $\mathit{LK}$. Let $h = \pr{\w{the}}{\w{man}}$ be the host term. The linked relative clause is built with an $\mathit{NP}$-gap that is filled by a copy of $h$. As in Example~\ref{ex:topic}, $\epsilon : \slc{\mathit{VP}}{\mathit{NP}}{h} \ders{\w{saw}} \epsilon : \pr{\w{saw}}{h}$ by \rw{5a}, \rw{2}, \rw{6} and \rw{3}. Then
{\small
\begin{alignat*}{2}
\epsilon : \slc{S}{\mathit{NP}}{h}
  &\der{\epsilon} \stk{\slc{\mathit{VP}}{\mathit{NP}}{h}} : \mathit{NP}  &&\quad (\rw{5a},\ S \rightarrow [\mathit{VP}]\mathit{NP})\\
  &\der{\w{Mary}} \stk{\slc{\mathit{VP}}{\mathit{NP}}{h}} : \w{Mary} &&\quad (\rw{2})\\
  &\der{\w{saw}} \epsilon : \pr{\w{Mary}}{\pr{\w{saw}}{h}} &&\quad (\rw{3})\\[4pt]
\epsilon : \slc{\mathit{RC}}{\mathit{NP}}{h}
  &\der{\epsilon} \stk{\slc{S}{\mathit{NP}}{h}} : \mathit{REL}  &&\quad (\rw{5a},\ \mathit{RC} \rightarrow [S]\mathit{REL})\\
  &\der{\w{who}} \stk{\slc{S}{\mathit{NP}}{h}} : \w{who} &&\quad (\rw{2})\\
  &\der{\w{Mary}\,\w{saw}} \epsilon : \pr{\w{who}}{\pr{\w{Mary}}{\pr{\w{saw}}{h}}} &&\quad (\rw{3}).
\end{alignat*}}%
Writing $r$ for the last term, the main derivation is
{\small
\begin{alignat*}{2}
\epsilon : S
  &\der{\epsilon} \stk{\mathit{VP}} : \mathit{NP}                          &&\quad (\rw{1},\ S \rightarrow [\mathit{VP}]\mathit{NP})\\
  &\der{\epsilon} \stk{\LINK{\mathit{NP}}{\mathit{RC}}, \mathit{VP}} : \mathit{NP}           &&\quad (\rw{7})\\
  &\der{\epsilon} \stk{N, \LINK{\mathit{NP}}{\mathit{RC}}, \mathit{VP}} : \mathit{DET}       &&\quad (\rw{1},\ \mathit{NP} \rightarrow [N]\mathit{DET})\\
  &\der{\w{the}} \stk{N, \LINK{\mathit{NP}}{\mathit{RC}}, \mathit{VP}} : \w{the}    &&\quad (\rw{2})\\
  &\der{\w{man}} \stk{\LINK{\mathit{NP}}{\mathit{RC}}, \mathit{VP}} : h             &&\quad (\rw{3})\\
  &\der{\w{who}\,\w{Mary}\,\w{saw}} \stk{\mathit{VP}} : \pr{h}{\Lk{r}} &&\quad (\rw{8})\\
  &\der{\w{laughed}} \epsilon : \pr{\pr{h}{\Lk{r}}}{\w{laughed}} &&\quad (\rw{3}).
\end{alignat*}}%
The emitted sequence is \w{the man who Mary saw laughed}. The final term (Fig.~\ref{fig:link}) attaches the relative clause as a linked tree whose object position holds a copy of the head noun phrase, as in the Dynamic Syntax analysis of relative clauses \cite{cann2005dynamics}.
\end{example}

\FloatBarrier
\section{Beyond context-freeness: stacked slashes}\label{sec:ssg}

By Theorem~\ref{thm:epg-cf}, the single filler carried by a slashed category keeps extended path grammars context-free. Cross-serial dependencies, as found in Dutch and Swiss German \cite{bresnan1982cross,shieber1985evidence}, require several constituents to be held at once. In the verb-cluster construction, every noun phrase of the clause precedes the whole cluster, and each must wait until the verb that selects it is reached. In this section we let a slashed category carry a \emph{stack} of pending fillers, each with its term. The additional power then comes from the two mechanisms that make Path Grammars distinctive, fillers placed \emph{in situ} and daughters deferred on the control stack, and no indices other than the fillers themselves are used.

\subsection{Stacked-slash path grammars}

A \emph{filler stack} is a sequence $\gamma = \fl{D_1}{\alpha_1} \cdots \fl{D_k}{\alpha_k}$ with $D_i \in N$ and $\alpha_i \in \Trm$, whose top entry is written rightmost. A \emph{slashed category} $\sst{A}{\gamma}$ is an $A$ that contains one gap for each entry of $\gamma$. The plain category $A$ is $\sst{A}{\epsilon}$, and the slashed category $\slc{A}{D}{\alpha}$ of Section~\ref{sec:epg} is $\sst{A}{\fl{D}{\alpha}}$.

\begin{definition}[Stacked-slash path grammar]\label{def:ssg}
A \emph{stacked-slash path grammar} is a tuple $E = (N, T, S, R, \mathit{TOP}, \mathit{GAP}, \mathit{LK})$ where $N$, $T$ and $S$ are as for CFGs, $R$ is a finite set of rules, and
\begin{itemize}
  \item $R$ consists of lexical rules $A \rightarrow a$ and binary rules $A \route{\rho} [B]\,C$ with a \emph{routing} $\rho \in \{\mathrm{path}, \mathrm{def}, \mathrm{split\text{-}def}, \mathrm{split\text{-}path}\}$;
  \item $\mathit{TOP} \subseteq N \times N \times N$ is a set of fronting licences, where $(A, D, B) \in \mathit{TOP}$ allows a $D$ to be fronted out of an $A$, which then continues as $B$;
  \item $\mathit{GAP} \subseteq N \times N$ is a set of \emph{gap sites}, where $(G, D) \in \mathit{GAP}$ says that a $G$ may be the gap of a $D$-filler;
  \item $\mathit{LK}$ is a finite set of LINK rules $A \rightarrow [\LINK{D}{C}]\,B$, as in Definition~\ref{def:epg}.
\end{itemize}
\end{definition}

\begin{definition}[Rewrite semantics for stacked slashes]\label{def:ssrw}
Stack symbols are slashed categories $\sst{B}{\gamma}$ and LINK sites $\LINK{D}{C}$, and foci are slashed categories $\sst{A}{\gamma}$ and terms. The relations $\der{s}$ and $\ders{s}$ are the least relations satisfying the following rules, which keep the rule numbers of Definition~\ref{def:erw}, with \rw{5a} and \rw{5b} absorbed into \rw{1}.
\begin{description}
  \item[\rw{1} (expand)] If $(A \route{\rho} [B]C) \in R$, then, according to the routing:
  \begin{itemize}
    \item if $\rho = \mathrm{path}$, then $X : \sst{A}{\gamma} \der{\epsilon} \stk{B, X} : \sst{C}{\gamma}$;
    \item if $\rho = \mathrm{def}$, then $X : \sst{A}{\gamma} \der{\epsilon} \stk{\sst{B}{\gamma}, X} : C$;
    \item if $\rho = \mathrm{split\text{-}def}$, then $X : \sst{A}{\gamma\,\fl{D}{\alpha}} \der{\epsilon} \stk{\sst{B}{\fl{D}{\alpha}}, X} : \sst{C}{\gamma}$;
    \item if $\rho = \mathrm{split\text{-}path}$, then $X : \sst{A}{\gamma\,\fl{D}{\alpha}} \der{\epsilon} \stk{\sst{B}{\gamma}, X} : \sst{C}{\fl{D}{\alpha}}$.
  \end{itemize}
  \item[\rw{2} (scan)] if $(A \rightarrow a) \in R$, then $X : A \der{a} X : a$;
  \item[\rw{3} (pop)] if $\tau \in \Trm$ and $\epsilon : \sst{B}{\gamma} \ders{s} \epsilon : \tau_B$ with $\tau_B \in \Trm$, then $\stk{\sst{B}{\gamma}, X} : \tau \der{s} X : \pr{\tau}{\tau_B}$;
  \item[\rw{4} (fronting)] if $(A, D, B) \in \mathit{TOP}$ and $\epsilon : D \ders{s} \epsilon : \alpha$ with $\alpha \in \Trm$, then $X : \sst{A}{\gamma} \der{s} X : \sst{B}{\gamma\,\fl{D}{\alpha}}$;
  \item[\rw{6} (gap)] if $(G, D) \in \mathit{GAP}$, then $X : \sst{G}{\fl{D}{\alpha}} \der{\epsilon} X : \alpha$;
  \item[\rw{7}, \rw{8} (LINK)] as in Definition~\ref{def:erw}: \rw{7} applies to plain categories, and \rw{8} derives the linked tree from $\epsilon : \sst{C}{\fl{D}{\tau}}$, a fresh stack that holds only the host $\tau$.
\end{description}
$\mathcal{L}(E)$ and $\mathcal{T}(E)$ are defined as in Definition~\ref{def:rw}.
\end{definition}

The routing path passes the whole stack to the path daughter, def passes it to the deferred daughter, split-def sends the top filler to the deferred daughter and the rest of the stack along the path, and split-path keeps the top filler on the path and sends the rest of the stack to the deferred daughter. Scanning and LINK introduction apply only to plain categories, and \rw{6} only to a single pending filler, so every filler is placed exactly once (Proposition~\ref{prop:ss-context}). Each fronted filler is derived from a plain category and emits at least one word. Its own derivation may include fronting. Pending fillers from the enclosing category stay outside that sub-derivation. As before, no filler enters a linked tree or the host of a LINK rule, so the island behaviour of Section~\ref{sec:epg} carries over \cite{ross1967constraints}.

The three new ingredients each have a linguistic counterpart. The routing fixes, for each construction, which daughter may contain the gaps, as the Foot Feature Principle does in GPSG \cite{gazdar1985gpsg} and the Nonlocal Feature Principle in HPSG \cite{pollard1994head}. A daughter that receives no stack is an island for that construction. A gap site $(D, D)$ lets a $D$ be realised either with its own words or as the gap of a fronted $D$, as in Section~\ref{sec:epg}. A gap category without rules of its own is an argument position that can only be filled from outside, as the arguments of the verbs in a West Germanic verb cluster precede the cluster \cite{evers1975transformational}. Gap sites are categories of the grammar, not symbols of the term, and the constructed term contains no traces. Finally, licences that change the category distinguish a domain that admits a single fronting, such as English topicalisation, $(S, \mathit{NP}, S')$ with no licences on $S'$, from a recursive domain $(S, D, S)$, such as the noun-phrase field before a verb cluster.

Two fillers on the same stack are separated only by the two split routings, and which one a rule uses decides whether their dependencies nest or cross. Consider fillers heard in the order $\alpha$, $\beta$, so that $\beta$ is on top. Split-path keeps $\beta$ on the path daughter, which is completed first, and defers $\alpha$: the gap of $\beta$ precedes that of $\alpha$, and the dependencies nest. Nesting is thus the direct consequence of the last-in, first-out filler stack. It is the pattern of the verb clusters of Standard German, in which the verbs appear in the reverse order of their arguments, and of the Nested Dependency Constraint of Fodor \cite{fodor1978parsing} (pp.~442, 448), illustrated by \w{Which violin is this sonata easy to play on?}, where one of the two dependencies is that of tough movement rather than fronting. Split-def hands $\beta$ to the deferred daughter, so the path daughter, which carries $\alpha$, is completed first: the gap of $\alpha$ precedes that of $\beta$, and the dependencies cross, as in the Dutch and Swiss German verb clusters of Section~\ref{sec:cross}. Crossing therefore requires a second reversal, through the control stack, which is also last in, first out. The formalism does not impose the Nested Dependency Constraint universally: the choice between nesting and crossing is fixed per construction by the routing of its rules.

Each extended path grammar has a translation using at most one pending filler per category.

\begin{proposition}\label{prop:ss-embed}
For every extended path grammar $E$ there is a stacked-slash path grammar $E^{\sharp}$ over $N \times \{0, 1\}$ such that, for all $A, D \in N$, $s \in T^*$ and $\alpha, \tau \in \Trm$, $\epsilon : A \ders{s} \epsilon : \tau$ in $E$ if and only if $\epsilon : (A, 0) \ders{s} \epsilon : \tau$ in $E^{\sharp}$, and $\epsilon : \slc{A}{D}{\alpha} \ders{s} \epsilon : \tau$ in $E$ if and only if $\epsilon : \sst{(A, 1)}{\fl{(D, 0)}{\alpha}} \ders{s} \epsilon : \tau$ in $E^{\sharp}$.
\end{proposition}

\begin{proof}
Write $A$ for $(A, 0)$ and $A'$ for $(A, 1)$, and take $(S, 0)$ as the start symbol. Each rule $A \rightarrow [B]C$ of $E$ gives the rules \mbox{$A \route{path} [B]\,C$}, \mbox{$A' \route{path} [B]\,C'$} and \mbox{$A' \route{def} [B']\,C$}. Lexical rules are kept on unprimed categories, each licence $(A, D)$ becomes $(A, D, A')$, each LINK rule $A \rightarrow [\LINK{D}{C}]B$ becomes $A \rightarrow [\LINK{D}{C'}]B$, and $\mathit{GAP} = \{(D', D) \mid D \in N\}$. Fronting is licensed only on unprimed categories, and every rule of a primed category passes its filler to exactly one daughter, so unprimed categories carry no filler and primed categories exactly one. The rules then correspond one to one: \rw{5a} to def, \rw{5b} to path and \rw{6} to the gap site $(D', D)$. The claim follows from the tree-level characterisations, Theorem~\ref{thm:epg-trees} and Theorem~\ref{thm:ss-trees} below, by induction on filled derivations. It is mechanised (Appendix~\ref{app:coq}).
\end{proof}

\subsection{An upper bound in the linear indexed languages}

\begin{definition}[Linear indexed grammar]\label{def:lig}
A \emph{linear indexed grammar} is a tuple $G = (N, T, I, S, R)$ where $N$, $T$ and $I$ are pairwise disjoint finite sets of non-terminals, terminals and \emph{indices}, $S \in N$, and $R$ is a finite set of productions of the two forms
{\small
\begin{alignat*}{2}
&A[\dd\eta] \rightarrow C_1[\,]\cdots C_{j-1}[\,]\; B[\dd\eta']\; C_{j+1}[\,] \cdots C_n[\,] &&\quad (n \geq 1,\ 1 \leq j \leq n,\ \eta, \eta' \in I^*),\\
&A[\,] \rightarrow a &&\quad (a \in T \cup \{\epsilon\}),
\end{alignat*}}%
with $A, B, C_k \in N$. The daughter $B$ is the \emph{distinguished} daughter.
\end{definition}

A production of the first form rewrites $A[\iota\eta]$, for any $\iota \in I^*$, to the right-hand side with $B[\iota\eta']$ in place of $B[\dd\eta']$, where the top of an index stack is written rightmost. The distinguished daughter thus inherits the mother's index stack after $\eta$ has been popped and $\eta'$ pushed, and all other daughters start with an empty stack. A production $A[\,] \rightarrow a$ applies only to $A[\,]$. Sentential forms, derivation trees and the language $\mathcal{L}(G) = \{w \in T^* \mid S[\,] \Rightarrow^* w\}$ are defined as for CFGs, viewing every pair $A[\iota]$ as a non-terminal. Productions without a distinguished daughter, $A[\,] \rightarrow C_1[\,] \cdots C_n[\,]$, and non-distinguished daughters with a fixed non-empty stack, which some presentations allow, can be simulated by a distinguished daughter that derives only $\epsilon$ and by chains of push productions, so these variants generate the same languages. Linear indexed languages coincide with the languages of Tree-Adjoining Grammars, Combinatory Categorial Grammars and Head Grammars \cite{vijayshanker1994equivalence}, the paradigm example of a mildly context-sensitive class \cite{joshi1985tree,joshi1991convergence}.

\begin{theorem}\label{thm:ss-lig}
For every stacked-slash path grammar $E$, $\mathcal{L}(E) = \mathcal{L}(\Gnat_E)$ for the linear indexed grammar $\Gnat_E$ with the indices $\{i_D \mid D \in N\}$, the productions $Z[\,] \rightarrow \epsilon$ and $X^D[\dd] \rightarrow X[\dd\, i_D]$ for all $X, D \in N$, where $Z$ and the $X^D$ are new non-terminals, and the following productions for the rules of $E$:
\[
\begin{array}{@{}ll@{}}
A \route{path} [B]C & A[\dd] \rightarrow C[\dd]\; B[\,]\\
A \route{def} [B]C & A[\dd] \rightarrow C[\,]\; B[\dd]\\
A \route{split\text{-}def} [B]C & A[\dd\, i_D] \rightarrow C[\dd]\; B^D[\,] \quad \text{for each } D \in N\\
A \route{split\text{-}path} [B]C & A[\dd\, i_D] \rightarrow C^D[\,]\; B[\dd] \quad \text{for each } D \in N\\
A \rightarrow a & A[\,] \rightarrow a\\
(A, D, B) \in \mathit{TOP} & A[\dd] \rightarrow D[\,]\; B[\dd\, i_D]\\
(G, D) \in \mathit{GAP} & G[\dd\, i_D] \rightarrow Z[\dd]\\
A \rightarrow [\LINK{D}{C}]B & A[\dd] \rightarrow Z[\dd]\; A_\ell[\,] \text{ and } A_\ell[\dd] \rightarrow B[\,]\; C^D[\dd], \text{ with } A_\ell \text{ new per rule}
\end{array}
\]
\end{theorem}

\begin{proof}
Erasing filler terms maps $\sst{A}{\fl{D_1}{\alpha_1} \cdots \fl{D_k}{\alpha_k}}$ to $A[i_{D_1} \cdots i_{D_k}]$, and filler terms never influence which rule applies. The distinguished daughter $Z$ restricts a production to an empty index stack, as \rw{6} and \rw{7} require, and $X^D$ starts an $X$ with a single pending $D$, as the split routings and \rw{8} require. As in the proof of Theorem~\ref{thm:epg-cf}, induction on the derivations of $\Gnat_E$, quantifying over all filler terms, gives $\mathcal{L}(\Gnat_E) \subseteq \mathcal{L}(E)$. Induction on $\ders{}$, with the pending categories of an item now carrying index stacks, gives the converse. The proof is mechanised (Appendix~\ref{app:coq}).
\end{proof}

\begin{corollary}\label{cor:ss-mcs}
The languages of stacked-slash path grammars are linear indexed languages, and they properly include the $\epsilon$-free context-free languages. Hence, for a fixed grammar, membership of a string of length $n$ is decidable in time $O(n^6)$ \cite{vijayshanker1993parsing}, the languages have the constant-growth property \cite{joshi1985tree}, and the class contains cross-serial dependency patterns (Proposition~\ref{prop:vc}). These are the properties that characterise a mildly context-sensitive class \cite{joshi1985tree,joshi1991convergence}.
\end{corollary}

\begin{proof}
The first claim is Theorem~\ref{thm:ss-lig}. Every path grammar is a stacked-slash path grammar with path routing and without licences, gap sites or LINK rules, every derivation from a plain category emits at least one word, and Proposition~\ref{prop:vc} gives a language that is not context-free. The remaining statements are the cited properties of linear indexed languages.
\end{proof}

\begin{remark}\label{rem:ss-open}
Whether every $\epsilon$-free linear indexed language is generated by a stacked-slash path grammar is open. Fronting extends an inherited stack by deriving a non-empty filler. LINK starts a fresh singleton stack with the host. A LIG may push indices silently. An $\epsilon$-free LIG whose binary productions are stack-preserving, whose unary productions are single-index pops, and whose pushes add a single index and have a non-empty left sister translates directly: each push becomes a fronting of that sister (using distinct copies of a sister category if it pushes more than one index), and each unary pop $A[\dd\,i] \rightarrow B[\dd]$ becomes a split-def rule $A \route{split\text{-}def} [G_i]\,B$ whose deferred daughter is a dedicated gap site for index $i$. Whether every $\epsilon$-free linear indexed language has a grammar of this form is an open normal-form question, comparable to the Greibach normal form for context-free grammars, and we leave it open. The mildly context-sensitive properties of Corollary~\ref{cor:ss-mcs} do not depend on it.
\end{remark}

\subsection{Structures and incrementality}

The filled derivations of Definition~\ref{def:filled} extend to filler stacks. Write $\sst{A}{\gamma} \Vdash_s \tau$ for the least relation closed under the following rules, for $(A \rightarrow a) \in R$, $(A \route{\rho} [B]C) \in R$, $(A, D, B) \in \mathit{TOP}$, $(G, D) \in \mathit{GAP}$ and $(A \rightarrow [\LINK{D}{C}]B) \in \mathit{LK}$ respectively:
\begin{description}
  \item[(S1)] $A \Vdash_a a$;
  \item[(S2)] if $\rho = \mathrm{path}$, $\sst{C}{\gamma} \Vdash_{s_1} \tau_1$ and $B \Vdash_{s_2} \tau_2$, then $\sst{A}{\gamma} \Vdash_{s_1 s_2} \pr{\tau_1}{\tau_2}$;
  \item[(S3)] if $\rho = \mathrm{def}$, $C \Vdash_{s_1} \tau_1$ and $\sst{B}{\gamma} \Vdash_{s_2} \tau_2$, then $\sst{A}{\gamma} \Vdash_{s_1 s_2} \pr{\tau_1}{\tau_2}$;
  \item[(S4)] if $\rho = \mathrm{split\text{-}def}$, $\sst{C}{\gamma} \Vdash_{s_1} \tau_1$ and $\sst{B}{\fl{D}{\alpha}} \Vdash_{s_2} \tau_2$, then $\sst{A}{\gamma\,\fl{D}{\alpha}} \Vdash_{s_1 s_2} \pr{\tau_1}{\tau_2}$;
  \item[(S4$'$)] if $\rho = \mathrm{split\text{-}path}$, $\sst{C}{\fl{D}{\alpha}} \Vdash_{s_1} \tau_1$ and $\sst{B}{\gamma} \Vdash_{s_2} \tau_2$, then $\sst{A}{\gamma\,\fl{D}{\alpha}} \Vdash_{s_1 s_2} \pr{\tau_1}{\tau_2}$;
  \item[(S5)] if $D \Vdash_{s_1} \alpha$ and $\sst{B}{\gamma\,\fl{D}{\alpha}} \Vdash_{s_2} \tau$, then $\sst{A}{\gamma} \Vdash_{s_1 s_2} \tau$;
  \item[(S6)] $\sst{G}{\fl{D}{\alpha}} \Vdash_{\epsilon} \alpha$;
  \item[(S7)] if $B \Vdash_{s_1} \tau_1$ and $\sst{C}{\fl{D}{\tau_1}} \Vdash_{s_2} \tau_2$, then $A \Vdash_{s_1 s_2} \pr{\tau_1}{\Lk{\tau_2}}$.
\end{description}

\begin{theorem}\label{thm:ss-trees}
For every stacked-slash path grammar, $\epsilon : \sst{A}{\gamma} \ders{s} \epsilon : \tau$ if and only if $\sst{A}{\gamma} \Vdash_s \tau$. In particular, $\mathcal{T}(E) = \{\tau \mid S \Vdash_s \tau \text{ for some } s\}$.
\end{theorem}

\begin{proof}
As for Theorem~\ref{thm:epg-trees}. In the completion invariant, a stack symbol $\sst{B}{\gamma}$ is completed by a term $\tau_B$ with $\sst{B}{\gamma} \Vdash_w \tau_B$, and each rewrite rule is matched by the corresponding rule above. The proof is mechanised (Appendix~\ref{app:coq}).
\end{proof}

\begin{proposition}\label{prop:ss-context}
If $\sst{A}{\fl{D_1}{\alpha_1} \cdots \fl{D_k}{\alpha_k}} \Vdash_s \tau$, then there is a term $\kappa$ with holes $\square_1, \dots, \square_k$, each occurring exactly once, such that $\tau$ is $\kappa$ with $\alpha_i$ substituted for $\square_i$, and such that $\sst{A}{\fl{D_1}{\alpha'_1} \cdots \fl{D_k}{\alpha'_k}} \Vdash_s \kappa[\alpha'_1, \dots, \alpha'_k]$ for all terms $\alpha'_1, \dots, \alpha'_k$.
\end{proposition}

\begin{proof}
By induction on the filled derivation. Path and def place the holes in one daughter, split-def and split-path place the top hole in the deferred or the path daughter and renumber the holes, (S5) fills the hole of the new filler with its term, (S6) is a single hole, and (S7) is closed, because the host and the linked tree carry no outer fillers. The proof is mechanised (Appendix~\ref{app:coq}).
\end{proof}

Proposition~\ref{prop:ss-context} generalises the observation after Definition~\ref{def:filled}: each pending filler is placed at exactly one gap, and where it is placed does not depend on the filler. The completion invariant of Theorem~\ref{thm:ss-trees} extends Corollary~\ref{cor:epg-incremental} in the same way.

\begin{corollary}[Incrementality with filler stacks]\label{cor:ss-incremental}
In every derivation $\epsilon : S \ders{s} \epsilon : \tau$ of a stacked-slash path grammar, the final term $\tau$ arises from the partial term of every item, including items inside nested sub-derivations, by replacing each open leaf with a subtree. Each pending filler is held by the slashed category, in the focus or on a stack, that will place it, or, while still under construction, by the fronting step that will push it.
\end{corollary}

\subsection{Cross-serial dependencies with arguments in situ}\label{sec:cross}

In Swiss German subordinate clauses such as \Next{} (adapted from Shieber~\cite{shieber1985evidence}), each verb selects the case of one of the preceding noun phrases, and the noun phrases appear in the same order as the verbs that select them. The verb \w{lönd} `let' selects the accusative \w{d'chind}, \w{hälfe} `help' selects the dative \w{em Hans}, and \w{aastriiche} `paint' selects the accusative \w{es huus}.

\exg. das mer d'chind em Hans es huus lönd hälfe aastriiche\label{lx:swiss}\\
that we the.children.\textsc{acc} the.\textsc{dat} Hans the.\textsc{acc} house let help paint\\
`that we let the children help Hans paint the house'

\noindent Write $a$ for an accusative noun phrase, $b$ for a dative noun phrase, and $c$ and $d$ for verbs that assign accusative and dative case. A string $w$ of noun phrases is followed by the string $\bar{w}$ of their verbs, obtained by replacing each $a$ with $c$ and each $b$ with $d$. Sentence \ref{lx:swiss} has the pattern $a_1\,b_1\,a_2\,c_1\,d_1\,c_2$, and the $k$-th noun phrase depends on the $k$-th verb, so the dependencies cross.

\begin{example}\label{ex:vc}
Let $E_{\mathit{VC}}$ have the licences $\mathit{TOP} = \{(S, A, S), (S, B, S), (S, A, \mathit{VC}), (S, B, \mathit{VC})\}$, the gap sites $\mathit{GAP} = \{(G_A, A), (G_B, B)\}$, the lexical rules $A \rightarrow a$, $B \rightarrow b$, $V_c \rightarrow c$, $V_d \rightarrow d$, and the binary rules
\[
\begin{array}{@{}l@{\qquad}l@{}}
\mathit{VC} \route{split\text{-}def} [\mathit{VP}_c]\, \mathit{VC} & \mathit{VC} \route{path} [V_c]\, G_A\\
\mathit{VC} \route{split\text{-}def} [\mathit{VP}_d]\, \mathit{VC} & \mathit{VC} \route{path} [V_d]\, G_B\\
\mathit{VP}_c \route{path} [V_c]\, G_A & \mathit{VP}_d \route{path} [V_d]\, G_B
\end{array}
\]
$S$ is the noun-phrase field, in which every noun phrase is fronted, and the last fronting moves into the verbal complex $\mathit{VC}$, which has no licences. The argument positions $G_A$ and $G_B$ have no rules of their own, so they can only be filled by fillers. For \ref{lx:swiss}, the main derivation is
{\small
\begin{alignat*}{2}
\epsilon : S
  &\der{a} \epsilon : \sst{S}{\fl{A}{a_1}} \der{b} \epsilon : \sst{S}{\fl{A}{a_1}\fl{B}{b_1}} \der{a} \epsilon : \sst{\mathit{VC}}{\fl{A}{a_1}\fl{B}{b_1}\fl{A}{a_2}} &&\quad (\rw{4} \times 3)\\
  &\der{\epsilon} \stk{\sst{\mathit{VP}_c}{\fl{A}{a_2}}} : \sst{\mathit{VC}}{\fl{A}{a_1}\fl{B}{b_1}} &&\quad (\rw{1},\ \text{split-def})\\
  &\der{\epsilon} \stk{\sst{\mathit{VP}_d}{\fl{B}{b_1}},\ \sst{\mathit{VP}_c}{\fl{A}{a_2}}} : \sst{\mathit{VC}}{\fl{A}{a_1}} &&\quad (\rw{1},\ \text{split-def})\\
  &\der{\epsilon} \stk{V_c,\ \sst{\mathit{VP}_d}{\fl{B}{b_1}},\ \sst{\mathit{VP}_c}{\fl{A}{a_2}}} : \sst{G_A}{\fl{A}{a_1}} &&\quad (\rw{1},\ \text{path})\\
  &\der{\epsilon} \stk{V_c,\ \sst{\mathit{VP}_d}{\fl{B}{b_1}},\ \sst{\mathit{VP}_c}{\fl{A}{a_2}}} : a_1 &&\quad (\rw{6})\\
  &\der{c} \stk{\sst{\mathit{VP}_d}{\fl{B}{b_1}},\ \sst{\mathit{VP}_c}{\fl{A}{a_2}}} : \pr{a_1}{c_1} &&\quad (\rw{3})\\
  &\der{d} \stk{\sst{\mathit{VP}_c}{\fl{A}{a_2}}} : \pr{\pr{a_1}{c_1}}{\pr{b_1}{d_1}} &&\quad (\rw{3})\\
  &\der{c} \epsilon : \pr{\pr{\pr{a_1}{c_1}}{\pr{b_1}{d_1}}}{\pr{a_2}{c_2}} &&\quad (\rw{3}),
\end{alignat*}}%
where subscripts distinguish occurrences and the fillers are derived by \rw{2}. The pops use sub-derivations such as $\epsilon : \sst{\mathit{VP}_d}{\fl{B}{b_1}} \der{\epsilon} \stk{V_d} : \sst{G_B}{\fl{B}{b_1}} \der{\epsilon} \stk{V_d} : b_1 \der{d} \epsilon : \pr{b_1}{d_1}$.
\end{example}

The filler stack is popped from the top, $a_2$ first, and each pop hands a noun phrase to a verb phrase that is deferred on the control stack. The control stack releases the deferred verb phrases in the reverse order, so the verbs are emitted as $c_1\,d_1\,c_2$, in the order of the noun phrases $a_1\,b_1\,a_2$, and each noun phrase appears in the term as the left sister of the verb that selects it. The crossing therefore comes from the interaction of the two stacks: the filler stack is last in, first out, and so is the control stack.

\begin{proposition}\label{prop:vc}
$\mathcal{L}(E_{\mathit{VC}}) = \{w\,\bar{w} \mid w \in \{a, b\}^+\}$, which is not context-free. Every string $w\,\bar{w}$ has exactly one term, $\pr{\cdots\pr{\pr{x_1}{v_1}}{\pr{x_2}{v_2}}\cdots}{\pr{x_n}{v_n}}$, where $w = x_1 \cdots x_n$ and $v_k$ is the verb of $x_k$. Hence the $k$-th noun phrase is placed as the argument of the $k$-th verb. The same holds in the verbal complex for arbitrary filler terms, so noun phrases of the same case are never exchanged.
\end{proposition}

\begin{proof}
A successful derivation from plain $S$ begins with fronting. Each filler is a lexical noun phrase. Fronting continues in $S$ until the derivation enters $\mathit{VC}$, from which $S$ is unreachable. At that point the filler stack lists the noun phrases in the order heard, with the last on top. Plain $\mathit{VC}$ cannot complete because split-def requires a filler and $G_A$ and $G_B$ have no rules, so when a single filler remains, applying split-def leaves a plain $\mathit{VC}$ on the path, and only the path rules can complete the verbal complex. By induction on the filler stack $\fl{D_1}{\alpha_1} \cdots \fl{D_k}{\alpha_k}$ of $\mathit{VC}$, it derives exactly the verbs of $D_1, \dots, D_k$ in this order and builds the term above with $\alpha_i$ in place of $x_i$. Intersecting the language with $a^+ b^+ c^+ d^+$ gives $\{a^n b^m c^n d^m \mid n, m \geq 1\}$, which is not context-free by the pumping lemma \cite{hopcroft2003automata}, and the context-free languages are closed under intersection with regular sets. The statement, except for non-context-freeness, is mechanised (Appendix~\ref{app:coq}).
\end{proof}

The term built for \ref{lx:swiss} is a left-branching sequence of predicate--argument pairs. It records which noun phrase is the argument of which verb, but not that the clause of each verb is the complement of the previous one, which we leave to a compositional semantics. Replacing the two split-def rules of $E_{\mathit{VC}}$ by $\mathit{VC} \route{split\text{-}path} [\mathit{VC}]\,\mathit{VP}_c$ and $\mathit{VC} \route{split\text{-}path} [\mathit{VC}]\,\mathit{VP}_d$ gives the mirror image found in Standard German: the language $\{w\,\bar{w}^R \mid w \in \{a, b\}^+\}$, in which the verbs appear in the reverse order and each noun phrase is the argument of the verb at the mirror position, so the dependencies nest. We have checked this grammar by exhaustive enumeration up to length 12 but have not mechanised it. Since routing is fixed per rule, the analysis of $E_{\mathit{VC}}$ itself depends only on the rules listed above.

\section{Relation to incremental and mildly context-sensitive formalisms}\label{sec:related}

\paragraph{Top-down and incremental parsing.}
Basic path-grammar derivation is a leftmost derivation structured around a stack of predicted right sisters, and is therefore closely related to predictive top-down parsing using pushdown automata \cite{hopcroft2003automata}. The psycholinguistic advantages and memory requirements of top-down, bottom-up, and left-corner strategies have been extensively studied \cite{abney1991memory,resnik1992left}, and stochastic top-down parsers have been used in incremental language modelling \cite{roark2001probabilistic}. Transition-based parsers, such as those by Nivre~\cite{nivre2008algorithms}, also operate from left to right using explicit stacks. Path Grammars differ from these parsing algorithms in that stack discipline is part of the \emph{grammar's} derivational semantics, which enables displacement and LINK to be stated directly as derivation rules. Because the derivation order is top-down, left-recursive rules (including the LINK rule in Example~\ref{ex:link}) are well-defined under our declarative least-fixed-point semantics but require tabling or a left-corner transformation to ensure termination in a practical parser.

\paragraph{Dynamic Syntax.}
The incremental perspective, the method of treating fronted material initially in an unfixed state and later merging it in place, and the LINK mechanism are all derived from Dynamic Syntax \cite{cann2005dynamics,kempson2001dynamic}. Dynamic Syntax constructs semantic trees decorated with typed lambda terms, under modal tree logic requirements. Path Grammars are purely syntactic and string-generating, and thus their generative capacity can be precisely determined in the context-free fragments (Theorems~\ref{thm:equivalence} and~\ref{thm:epg-cf}) and bounded by the linear indexed languages with stacked slashes (Theorem~\ref{thm:ss-lig}). Path Grammars do not model the underspecification and update operations of Dynamic Syntax, except for the two mechanisms discussed here.

\paragraph{Slash categories.}
Our slash categories follow GPSG \cite{gazdar1985gpsg}. Here, $A/D$ is an $A$ containing a $D$-gap, and the slash feature is percolated to a single daughter. As in GPSG, the set of categories is finite, and the weak generative capacity stays context-free. The difference is that our slash carries filler terms along with it, allowing the fillers to be incorporated in place. The slash in Combinatory Categorial Grammar \cite{steedman2000syntactic} indicates function--argument directionality rather than a gap, and is somewhat loosely related to our slash.

\paragraph{Mildly context-sensitive formalisms.}
Cross-serial dependencies in Dutch and Swiss German show that natural languages are not, in general, context-free \cite{bresnan1982cross,shieber1985evidence}. Earlier arguments to that effect were found wanting \cite{pullum1982natural}. Mildly context-sensitive formalisms \cite{joshi1985tree,joshi1991convergence,kallmeyer2010parsing}, including Tree-Adjoining Grammar \cite{joshi1997tag} and Linear Indexed Grammar (LIG) \cite{gazdar1988applicability}, extend context-free power in a controlled way, and several of them are weakly equivalent \cite{vijayshanker1994equivalence}. Theorem~\ref{thm:epg-cf} shows that the slash and LINK extensions of Section~\ref{sec:epg} stay within the context-free languages. Stacked-slash grammars reach the mildly context-sensitive range while staying within the linear indexed languages (Corollary~\ref{cor:ss-mcs}). Unlike a LIG, they use no index other than the pending fillers themselves, and their cross-serial dependencies arise from the interaction of the filler stack with the control stack. The LINK mechanism resembles TAG adjunction only informally: it attaches a linked tree at a designated site but does not split the host.
Minimalist Grammars \cite{stabler1997derivational} also fall within the mildly context-sensitive class. They are weakly equivalent to multiple context-free grammars \cite{michaelis2001derivational,harkema2001characterization}, whose languages properly include the tree-adjoining languages \cite{seki1991multiple}, so Minimalist Grammars are strictly more expressive than LIG, TAG and stacked-slash grammars. We add to this line of research a formalism whose derivations are themselves incremental, with machine-checked results at two levels of generative capacity: context-free for basic and extended Path Grammars, and within the linear indexed languages for stacked slashes.

\section{Efficiency, coverage and open questions}\label{sec:discussion}

\paragraph{What the formalism provides and does not.}
Path Grammars provide a CFG-equivalent derivational semantics in which words are generated in surface order and every intermediate item describes a connected partial tree (Corollary~\ref{cor:incremental}). Slash categories and LINK structures enrich the structures built without deviating from the context-free languages (Theorem~\ref{thm:epg-cf}). This results in recognition in cubic time, but implies that cross-serial dependencies cannot be generated. Stacked slashes remove this limitation at the cost of $O(n^6)$ recognition (Corollary~\ref{cor:ss-mcs}), while keeping the separation of surface order and structure: fillers are still placed \emph{in situ}. The depth of the filler stack thus offers a choice between efficiency and coverage within a single derivation architecture: depth 0 gives context-free derivation trees, depth 1 the richer structures of Section~\ref{sec:epg} with cubic recognition, and unbounded depth cross-serial dependencies.

\paragraph{Unresolved questions.}
Several questions remain. First, are the stacked-slash languages exactly the $\epsilon$-free linear indexed languages (Remark~\ref{rem:ss-open})? Second, the term built for a verb cluster records predicate--argument pairs but not clausal subordination; how should a compositional semantics recover the embedding of each verb's clause? Third, can an incremental tabular parser exploit the left-to-right derivation order to improve on the general $O(n^6)$ bound for grammars of practical interest?

In another direction, terms constructed through derivation serve as a natural interface to compositional semantics: a type-driven interpretation of $\pr{\tau_1}{\tau_2}$ and $\Lk{\tau}$ would generate meanings incrementally, as in Dynamic Syntax. In terms of processing, the depth of the control stack provides a measure of memory load, which can be evaluated against left-corner and other strategies \cite{abney1991memory,resnik1992left} and reading-time data. Finally, pending fillers could be attached as unfixed daughters as soon as they are introduced, as in Dynamic Syntax, which would make the partial trees of extended derivations connected throughout (Remark~\ref{rem:unfixed}).

\section{Conclusion}\label{sec:conclusion}

We introduced Path Grammars, which reinterpret context-free derivation as a stack-controlled path traversing a phrase-structure tree from left to right. We proved that Path Grammars generate exactly the unlabelled derivation trees of their underlying context-free grammars and emit words in surface order. Extending the formalism with slashed categories and LINK structures allows fronted constituents to be placed in their canonical positions and adjuncts to be built as linked trees sharing a copy of the host, while keeping the language context-free and recognisable in cubic time. Letting a slashed category carry a stack of fillers makes the formalism mildly context-sensitive: its languages are linear indexed languages, and it generates the cross-serial dependencies of Swiss German with every argument placed in its canonical position. The crossing comes from the interaction of the filler stack and the control stack, not from additional indices. The correspondence theorems, the incrementality results, the upper bound and the cross-serial example are mechanised in Rocq.

{\interlinepenalty=10000
\section*{Code availability}
The Rocq development described in Appendix~\ref{app:coq} is available at \url{https://github.com/StergiosCha/path-grammars-rocq} and is archived on Zenodo at \url{https://doi.org/10.5281/zenodo.24788209}. It consists of five files: \texttt{PathGrammars.v}, \texttt{ExtendedPathGrammars.v}, \texttt{Doubling.v}, \texttt{StackedSlashPathGrammars.v} and \texttt{CrossSerial.v}, written for Coq~8.18 (now Rocq).\par}

\appendix

\section{Mechanisation in Rocq}\label{app:coq}

The results of this paper have been mechanised in Rocq \cite{coq2023}. The development was written for Coq~8.18, and the system has since been renamed Rocq. It consists of five files, available from the repository and Zenodo archive cited above, and uses no axioms beyond those of the core logic: \texttt{Print Assumptions} reports that every main theorem is closed under the global context, and the development contains no admitted proofs. In \texttt{PathGrammars.v}, \texttt{ExtendedPathGrammars.v} and \texttt{StackedSlashPathGrammars.v}, the sub-derivations of \rw{3} (and of \rw{4} and \rw{8}) are also flattened into a stack machine whose configurations are a list of suspended enclosing items and a current item. The machine is proved equivalent to the nested rewrite semantics, and a global completion invariant over its configurations mechanises the composition of nested items with their enclosing items in Corollaries~\ref{cor:incremental}, \ref{cor:epg-incremental} and~\ref{cor:ss-incremental}.

\paragraph{\texttt{PathGrammars.v}.}
Rules, terms, foci and items are defined as in Definition~\ref{def:pg}. The relation $\ders{s}$ of Definition~\ref{def:rw} is an inductive predicate \texttt{derives}, in which \rw{3} has the sub-derivation as a premise (Listing~\ref{lst:derives}). The main results are:
\begin{itemize}
  \item \texttt{derivation\_shape}: the recursive form of Proposition~\ref{prop:shape}; that foci are single non-terminals or terms, and which rules apply to which, is enforced by the types of the formalisation;
  \item \texttt{path\_cfg\_equivalence}: $\epsilon : A \ders{w} \epsilon : \tau$ iff $\tau$ is an unlabelled derivation tree of $G_P$ for $A$ with yield $w$ (Theorem~\ref{thm:equivalence});
  \item \texttt{weak\_equivalence}, \texttt{cnf\_path\_equivalence} and \texttt{translations\_inverse}: $\mathcal{L}(P) = \mathcal{L}(G_P)$, every CNF grammar and its canonical path grammar have the same strings and unlabelled derivation trees, and the two translations are mutually inverse (Corollary~\ref{cor:weak});
  \item \texttt{incremental\_order}, \texttt{item\_completion} and \texttt{nested\_item\_completion}: Corollary~\ref{cor:incremental}, including items inside nested sub-derivations;
  \item \texttt{machine\_equivalence}: the flattened stack machine of Remark~\ref{rem:pda} is equivalent to Definition~\ref{def:rw}.
\end{itemize}
The completeness direction is proved for an arbitrary stack, as in the proof of Theorem~\ref{thm:equivalence}. Soundness uses the completion invariant \texttt{content}, which is the formal counterpart of ``$(w,\tau)$ completes $c$''.

\lstdefinelanguage{Coq}{
  morekeywords={Require, Import, Inductive, Definition, Fixpoint, Lemma, Theorem,
                Corollary, Proof, Qed, match, with, end, forall, exists, Prop, Type,
                Variable, Variables, Section, End},
  sensitive=true,
  morecomment=[s]{(*}{*)},
}

\lstset{
  language=Coq,
  basicstyle=\small\ttfamily,
  keywordstyle=\bfseries,
  commentstyle=\itshape,
  showstringspaces=false,
  breaklines=true,
  frame=single,
  framerule=0.5pt,
  captionpos=b,
  columns=flexible,
  keepspaces=true,
}

\begin{lstlisting}[float=tbp,caption={The derivation relation of basic path grammars and the main theorem (excerpt of \texttt{PathGrammars.v}).},label={lst:derives}]
Inductive derives : item -> list terminal -> item -> Prop :=
  | d_refl : forall c, derives c [] c
  | d_rw1 : forall X A B C s c',   (* expand *)
      In (PRule A B C) R ->
      derives (B :: X, FNT C) s c' ->
      derives (X, FNT A) s c'
  | d_rw2 : forall X A a s c',     (* scan *)
      In (TRule A a) R ->
      derives (X, FT (Leaf a)) s c' ->
      derives (X, FNT A) (a :: s) c'
  | d_rw3 : forall X B t tB s1 s2 c',   (* pop *)
      derives ([], FNT B) s1 ([], FT tB) ->
      derives (X, FT (Node t tB)) s2 c' ->
      derives (B :: X, FT t) (s1 ++ s2) c'.

Theorem path_cfg_equivalence : forall A w t,
  derives ([], FNT A) w ([], FT t) <-> cfg_der A w t.
\end{lstlisting}

\paragraph{\texttt{ExtendedPathGrammars.v}.}
This file adds slashed stack symbols and foci carrying filler terms, LINK sites, linked terms and rules \rw{4}--\rw{8}, together with the grammar $\Gflat_E$ of Theorem~\ref{thm:epg-cf}. The main results are:
\begin{itemize}
  \item \texttt{epg\_weakly\_context\_free}: $\mathcal{L}(E) = \mathcal{L}(\Gflat_E)$ (Theorem~\ref{thm:epg-cf});
  \item \texttt{epg\_epsilon\_free} and \texttt{basic\_fragment}: extended path grammars do not generate the empty string, and on rules of the basic forms they build exactly the derivation trees of the underlying CFG (Corollary~\ref{cor:epg-cf});
  \item \texttt{epg\_tree\_characterisation}: Theorem~\ref{thm:epg-trees}, for plain and slashed start categories, with the filled derivations of Definition~\ref{def:filled} formalised as \texttt{tder};
  \item \texttt{unique\_gap}: the term built for a slashed category is a one-hole context, independent of the filler, applied to the filler (the observation after Definition~\ref{def:filled});
  \item \texttt{epg\_item\_completion}, \texttt{epg\_machine\_equivalence} and \texttt{epg\_nested\_item\_completion}: Corollary~\ref{cor:epg-incremental}, including items inside the sub-derivations of \rw{3}, \rw{4} and \rw{8}, and the equivalence of the flattened machine;
  \item \texttt{binding\_example}: for the grammar of Example~\ref{ex:topic} with \w{himself} and \w{John} in place of \w{Bill} and \w{Mary}, the only term built for \ref{lx:refl} is $\pr{\w{John}}{\pr{\w{likes}}{\w{himself}}}$.
\end{itemize}

\paragraph{\texttt{Doubling.v}.}
This file instantiates the extended development with the grammar of Corollary~\ref{cor:doubling}. The theorems \texttt{doubling\_language} and \texttt{doubling\_terms} state that the language is $\{\w{a}\,\w{r}^n \mid n \geq 0\}$ and that the expanded yield of the term built for $\w{a}\,\w{r}^n$ contains exactly $2^n$ occurrences of \w{a}. The theorems \texttt{unique\_output}, \texttt{exact\_projection} and \texttt{not\_ultimately\_periodic}, contributed by the second author, state that $\tau_n$ is the only term for $\w{a}\,\w{r}^n$, that the numbers of occurrences of \w{a} in the expanded yields are exactly the powers of two, and that this set of numbers is not ultimately periodic.

\paragraph{\texttt{StackedSlashPathGrammars.v}.}
This file defines stacked-slash path grammars (Definitions~\ref{def:ssg} and~\ref{def:ssrw}), reusing the terms of \texttt{ExtendedPathGrammars.v}, with filler stacks as lists whose head is the top entry. The set $N$ of non-terminals is given as a complete finite list. The main results are:
\begin{itemize}
  \item \texttt{ssg\_lig\_equivalence}: $\mathcal{L}(E) = \mathcal{L}(\Gnat_E)$ (Theorem~\ref{thm:ss-lig}), where $\Gnat_E$ is a finite list of productions of a linear indexed grammar with a tree-based derivation predicate;
  \item \texttt{tder\_nonempty} and \texttt{ssg\_epsilon\_free}: fillers are non-empty and the languages are $\epsilon$-free;
  \item \texttt{ssg\_tree\_characterisation} and \texttt{ssg\_item\_completion}: Theorem~\ref{thm:ss-trees};
  \item \texttt{linear\_context}: Proposition~\ref{prop:ss-context}, with the holes of the context a permutation of $0, \dots, k-1$;
  \item \texttt{ssg\_machine\_equivalence} and \texttt{ssg\_nested\_item\_completion}: Corollary~\ref{cor:ss-incremental}, including items inside the sub-derivations of \rw{3}, \rw{4} and \rw{8};
  \item \texttt{epg\_embedding} and \texttt{epg\_embedding\_slashed}: Proposition~\ref{prop:ss-embed} for plain and for slashed start categories, for the derivations of \texttt{ExtendedPathGrammars.v};
  \item \texttt{epg\_embedding\_trees} and \texttt{epg\_embedding\_language}: the same embedding for filled derivations and for languages.
\end{itemize}

\paragraph{\texttt{CrossSerial.v}.}
This file instantiates the stacked-slash development with the grammar $E_{\mathit{VC}}$ of Example~\ref{ex:vc}. The theorems \texttt{vc\_language}, \texttt{vc\_unique\_term} and \texttt{vc\_alignment} state the language, the uniqueness of the term and its shape in Proposition~\ref{prop:vc}. The theorem \texttt{vc\_crossing\_fillers} states the same alignment in the verbal complex for arbitrary filler terms, so that noun phrases of the same case are never exchanged.

\paragraph{Not mechanised.}
The following are not mechanised: the non-context-freeness of $\{w\,\bar{w}\}$ in Proposition~\ref{prop:vc}; the final step of Corollary~\ref{cor:doubling}, from the failure of ultimate periodicity to the semilinearity of multiple context-free languages; the cited results on parsing complexity, on the equivalence of LIG with TAG, CCG and Head Grammar, and on the properties of mildly context-sensitive languages; the split-path variant of $E_{\mathit{VC}}$ in Section~\ref{sec:cross}, which is checked only by enumeration; and the standard equivalence between the rewriting definitions of CFGs and LIGs (Definitions~\ref{def:cfg} and~\ref{def:lig}) and the tree-based derivation predicates used in the formalisation.

\FloatBarrier
\bibliographystyle{plain}
\bibliography{references}

\end{document}